\pdfoutput=1

\documentclass[10pt,twocolumn,letterpaper]{article}

\usepackage[pagenumbers]{cvpr}%

\usepackage{colortbl}%
\definecolor{constantcolor}{HTML}{1945A6}%
\definecolor{schedulecolor}{HTML}{0E8571}%
\newcommand{\constantrow}{\rowcolor{constantcolor!14}}
\newcommand{\schedulerow}{\rowcolor{schedulecolor!18}}

\usepackage{float}%
\usepackage[normalem]{ulem}%

\definecolor{cvprblue}{rgb}{0.21,0.49,0.74}
\usepackage[pagebackref,breaklinks,colorlinks,allcolors=cvprblue]{hyperref}

\hypersetup{pdftitle={Structure over Appearance: Label-Efficient Pretraining for Neural Radiance Fields},
  pdfauthor={Kohsuke Ide, Ryousuke Yamada, Yue Qiu, Yoshihiro Fukuhara, Hirokatsu Kataoka, Yutaka Satoh}}

\title{Structure over Appearance: \\
Label-Efficient Pretraining for Neural Radiance Fields
}

\author{%
Kohsuke Ide$^{1,2}$ \quad Ryousuke Yamada$^{1,3}$ \quad Yue Qiu$^{1}$ \quad Yoshihiro Fukuhara$^{1,4}$\\[-3pt]
Hirokatsu Kataoka$^{1,5}$ \quad Yutaka Satoh$^{1,2}$\\[-3pt]
{\footnotesize\begin{tabular}[t]{@{}c@{}}
$^{1}$National Institute of Advanced Industrial Science and Technology (AIST) \quad $^{2}$University of Tsukuba\\
$^{3}$Fundamental AI Lab, University of Technology Nuremberg \quad $^{4}$CADDi \quad $^{5}$Visual Geometry Group (VGG), University of Oxford
\end{tabular}}
}

\newcommand{\qhead}[2]{\par\addvspace{8pt plus 2pt minus 2pt}\vfil\penalty5000\vfilneg%
  \noindent\textbf{\uline{#1: #2}}\par\nobreak}
\newcommand{\ans}{\noindent\textbf{A:}\ }

\begin{document}
\maketitle

\begin{abstract}
Labels for 3D object detection are expensive, and self-supervised pretraining on neural radiance
fields can reduce the number of labels needed. NeRF-MAE, a masked autoencoder for radiance fields,
reconstructs occupancy and color with equal weight, although the two signals carry different
information: occupancy describes the geometric structure of a scene, and color describes its appearance. We
study how the color loss should be weighted when pretraining an encoder for detection. We vary only
this weight and find that a low color weight, either throughout pretraining or only in its early phase, yields representations that
transfer better with few labels. With our default pretraining settings and $10\%$ of the Front3D labels (twelve scenes), a constant color
weight of $0.1$ improves average precision (AP@50) from $0.109$ with equal weighting to $0.171$. A
structure-first schedule, which starts with occupancy only and gradually introduces color, achieves
$0.149$. Both strategies also outperform equal weighting with $25\%$, $50\%$ and $100\%$ of the
labels. A low color weight also makes the finetuned detector rely less on color. On held-out scenes with $10\%$ of the labels, removing
the color decreases AP@50 by $46\%$ for equal weighting, $29\%$ for the schedule and $10\%$ for the constant weight. Making the scenes brighter decreases it by $30\%$, $16\%$ and $5\%$.
The timing of color supervision also matters: with $100\%$ of the labels, the schedule
outperforms a constant weight equal to its mean. Pretraining with a randomly
shuffled occupancy target performs worse than training from scratch, which suggests that the gain from pretraining depends on the
spatial structure of this target. On the real-world ScanNet dataset with $100\%$ of the labels,
pretraining improves semantic voxel labeling, and the color weight has little effect on voxel labeling or detection.
\end{abstract}

\section{Introduction}
\label{sec:intro}

\begin{figure*}[t]
  \centering
  \includegraphics[width=\textwidth]{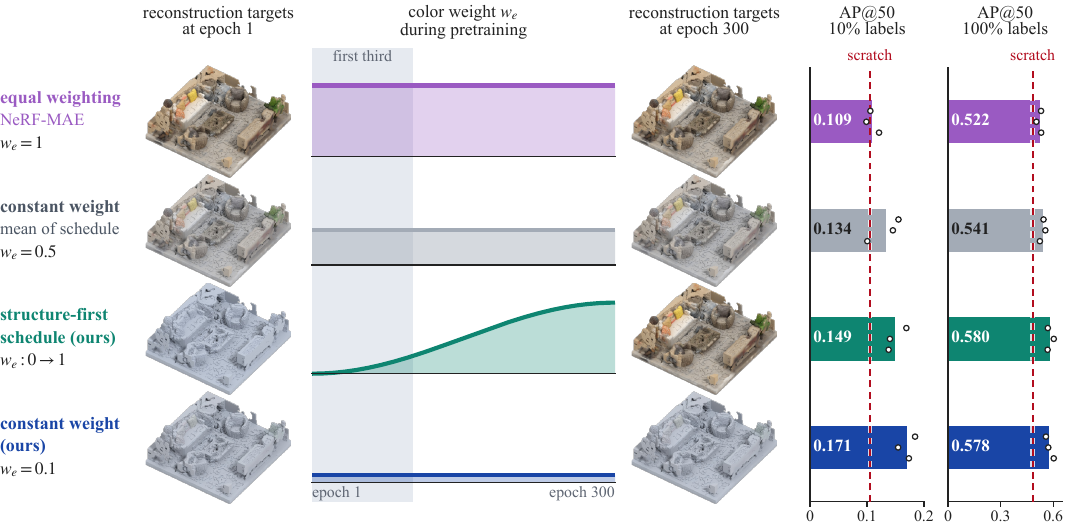}
  \caption{\textbf{Weighting the color loss during pretraining.} Each row shows one weighting strategy. The
  renderings show the reconstruction targets at the first and the last epoch for the voxel grid of a Front3D
  living room, viewed from above. Occupancy, shown in gray, always has weight $1$, and the saturation of the color
  indicates its current weight $w_e$. The constant weight of $0.5$ equals the mean of the structure-first
  schedule. Right: AP@50 on the test split with $10\%$ and $100\%$ of the labels after 300 epochs of pretraining (bars: mean, dots:
  pretraining seeds, dashed line: training from scratch). The two strategies with a low color weight in the first
  third of pretraining, the structure-first schedule and the constant weight of $0.1$, achieve the highest AP@50.}
  \label{fig:teaser}
\end{figure*}

The representation learned by a masked autoencoder depends on its reconstruction target. For
images~\citep{he2022mae}, the target is color, and for point
clouds~\citep{yu2022pointbert,pang2022pointmae}, it is geometry. A neural radiance field
(NeRF)~\citep{mildenhall2020nerf} sampled on a voxel grid contains both in one volume: occupancy,
which describes the geometric structure of the scene, i.e., where surfaces are, and color, which describes its
appearance. NeRF-MAE~\citep{irshad2024nerfmae}, a masked autoencoder for such grids, reconstructs the
two with equal weight. Reconstructing color could provide the encoder with additional detail or
compete with the occupancy target. If the two targets compete, both the weight and the timing of color
supervision may matter.

The effect of color may depend on the downstream task. We consider 3D object
detection on radiance grids, i.e., RGBA voxel grids sampled from NeRFs that are trained on posed
images~\citep{hu2023nerfrpn}. A detector has to predict the
position, extent and orientation of each object, and point-cloud detectors can do so from geometry
alone~\citep{qi2019votenet}. Labels for this task are expensive, since every object has to be
annotated with an oriented 3D box. We therefore evaluate pretraining in terms of label efficiency,
i.e., the accuracy of the finetuned detector with different fractions of the labels.

How should occupancy and color be combined when pretraining an encoder for detection? Current methods
reconstruct all targets jointly with fixed loss
weights~\citep{irshad2024nerfmae,xu2024gaussianpretrain}. Loss-balancing methods adapt the weights
to the losses or their gradients~\citep{kendall2018multitask,chen2018gradnorm}, not to the downstream
task. A radiance grid provides only two targets, so a single scalar, the
weight of the color loss, determines how they are combined. We vary this weight and keep the
input, the encoder and the occupancy target fixed (\cref{fig:teaser}). Constant weights between $0$ and $1$ control the amount of color supervision,
and schedules control its timing. Our \emph{structure-first schedule} starts with occupancy only and
gradually introduces color. We use the encoder and masking strategy of NeRF-MAE and the detector of
NeRF-RPN~\citep{hu2023nerfrpn}, and compare all variants with the same configuration and number of
epochs.

We find that a low color weight, either throughout pretraining or only in its early phase, improves label efficiency. A constant weight of $0.1$ achieves
$0.171$ AP@50 and the structure-first schedule $0.149$ with $10\%$ of the
Front3D~\citep{fu2021front3d} labels (twelve scenes), compared with $0.109$ for equal weighting and
$0.105$ for training from scratch. On average, both outperform equal weighting at every label fraction on the
validation and the test split. With $10\%$, $25\%$ and $50\%$ of the labels, they also do so on the training scenes that are not used for finetuning.
On the test split and on these scenes, the gains over equal weighting hold for other random $10\%$ subsets of the labeled
scenes. When we pretrain for $300$ epochs with the settings of the NeRF-MAE checkpoint, however, equal weighting performs better than with our default settings. The constant weight then outperforms it by only $0.016$ in test AP@50 with $10\%$ of the labels but by $0.047$ with $100\%$. On the test split of ScanNet~\citep{dai2017scannet} with $100\%$ of the labels, equal weighting and our two
strategies perform similarly in detection and semantic voxel labeling.

The color weight also changes what the encoder and the detector learn. With equal weighting, the encoder learns occupancy more slowly, and the finetuned detector relies more on
color. We measure this reliance by changing only the input of the detector, on the unused Front3D training scenes with $10\%$ of the labels. When we give all voxels of a scene the same color, AP@50 decreases by $46\%$ for equal weighting, $29\%$ for the schedule and $10\%$ for the
constant weight of $0.1$. Larger constant weights lead to larger decreases. With our default settings, equal weighting is also less robust to changes in brightness: when all colors are multiplied by $1.5$, AP@50 decreases by $30\%$, compared with $5\%$ for the constant weight of $0.1$.
Removing the color also decreases AP most for equal weighting, both with the settings of NeRF-MAE and on ScanNet with $100\%$ of the labels.

On Front3D, performance depends on the timing of color supervision and on the spatial structure of
the occupancy target. With $100\%$ of
the labels, the schedule outperforms a constant weight equal to its mean of $0.5$ but has no clear advantage over the lower
constant weight of $0.1$, which is also low early in pretraining. When the occupancy target, which also determines where the color loss is computed, is
randomly shuffled across voxels, AP@50 drops below that of training from scratch.

Our contributions are as follows. First, we show that a low color weight, either throughout pretraining or only in its early phase,
improves detection on radiance grids with few labels, and we propose two simple weighting
strategies, a small constant weight and the structure-first schedule. Second, we
compare constant weights, schedules and loss balancing in the same setting and show that the
amount of color supervision and, with $100\%$ of the labels, its timing affect performance. Third, we show that, compared with equal weighting, a low color weight reduces the reliance of the
detector on color and, with our default settings, a low constant weight also makes it more robust to changes in brightness.

\section{Related Work}
\label{sec:related}

\subsection{Self-Supervised Pretraining for 3D Representations}
Masked autoencoding, established for images~\citep{he2022mae} and shown to be data-efficient for
video~\citep{tong2022videomae}, is now widely used for point clouds. Point-BERT and Point-MAE extend
masked modeling to point clouds~\citep{yu2022pointbert,pang2022pointmae}, PointGPT formulates pretraining as
autoregressive generation~\citep{chen2023pointgpt}, and other works add cross-modal
teachers~\citep{dong2023act,qi2023recon} or predict patch centers instead of providing them to the
decoder~\citep{zhang2024pcpmae}. Another line of work uses neural rendering as the pretext task and
supervises point or voxel encoders through differentiable
rendering~\citep{huang2023ponder,zhu2025ponderv2,yang2024unipad}. Other methods predict targets
in latent space~\citep{assran2023ijepa,bardes2024vjepa} or contrast object-level
features~\citep{henaff2021detcon}. These works focus on what the pretext task reconstructs or
predicts. We keep the reconstruction targets of NeRF-MAE and study how to weight the color target.

\subsection{Reconstruction Targets and Curriculum Learning}
For Gaussian splats~\citep{kerbl2023gaussian}, GaussianPretrain jointly reconstructs RGB, depth and
occupancy~\citep{xu2024gaussianpretrain}, Gaussian-MAE reconstructs the attributes of masked
Gaussians~\citep{ma2025shapesplat}, SceneSplat adds vision-language
supervision~\citep{li2025scenesplat}, and UniSplat combines dual masking with coarse-to-fine
refinement~\citep{zhou2026unisplat}. Closest to our setting,
NeRF-MAE~\citep{irshad2024nerfmae} pretrains on NeRF radiance and density grids by jointly
reconstructing all channels and follows the detection protocol of
NeRF-RPN~\citep{hu2023nerfrpn} for evaluation. We use its encoder, masking strategy and targets, and vary the weight
of the color target, which NeRF-MAE sets equal to that of occupancy.

Several methods use geometric targets. MSP predicts the geometric shape of masked points in indoor
scenes and uses color prediction as an auxiliary task~\citep{jiang2023msp}. Pretraining methods for LiDAR
reconstruct
occupancy~\citep{min2023occupancymae,abdelsamad2025nomae} or the geometry of masked
points~\citep{lin2024bevmae}, and OccFeat predicts occupancy together with distilled image features
for camera-based BEV perception~\citep{sirko2024occfeat}. In our
experiments on Front3D with $10\%$ and $100\%$ of the labels, an encoder pretrained to reconstruct only occupancy
transfers better than one pretrained with equal weighting (\cref{sec:experiments}).

Schedules are often used to optimize radiance fields. 3D Gaussian splatting
first optimizes only the zero-order color component and introduces one spherical-harmonics band every
thousand iterations~\citep{kerbl2023gaussian}. BARF anneals positional-encoding frequencies from coarse
to fine~\citep{lin2021barf}, consistent with the spectral bias of neural
networks~\citep{rahaman2019spectral}. DBARF first emphasizes the depth and photometric losses of its
pose optimizer and shifts the weight to the RGB loss of a generalizable NeRF during
training~\citep{chen2023dbarf}. For pretraining, curriculum learning~\citep{bengio2009curriculum} has
been applied to masking. CL-MAE learns to generate masks of increasing
difficulty~\citep{madan2024clmae}, and a dual-stream point-cloud autoencoder shifts from geometric to
semantic masking~\citep{yin2025beyondrandom}. Learning tasks
sequentially can also outperform joint multi-task learning~\citep{pentina2015curriculum}, and a two-stage
method for RGB-D data pretrains first with contrastive learning and then with masked
autoencoding~\citep{jamal2025mmcmae}. In contrast, our structure-first schedule gradually introduces the
color target within a single pretraining run, while the weight of the occupancy loss is kept constant.

Loss-balancing methods such as uncertainty weighting~\citep{kendall2018multitask} and
GradNorm~\citep{chen2018gradnorm} adapt the relative weights of jointly optimized objectives. We
include uncertainty weighting in our comparison and find that it performs similarly to or worse than equal weighting
(\cref{sec:experiments}).

\subsection{Detection on Radiance Fields}
NeRF-RPN introduced object detection on RGBA voxel grids sampled from NeRFs~\citep{hu2023nerfrpn}.
Subsequent detectors on these grids fuse multi-scale features with channel
attention~\citep{zhu2025nerfc3d} or process RGB and density separately before fusing
them~\citep{wang2026featurealign}. NeRF-Det and its successors combine NeRF geometry with multi-view
detection~\citep{xu2023nerfdet,huang2025nerfdetpp}, which projects image features into a voxel
volume~\citep{rukhovich2022imvoxelnet}. NeRF-DetS adds adaptive sampling and view-wise
fusion~\citep{huang2024nerfdets}, and GO-N3RDet uses opacity consistency~\citep{li2025gon3rdet}. These
works improve the detector, whereas we study the pretraining objective. Detection has also been studied on Gaussian splats~\citep{yan2025gaussiandet} and with
feed-forward geometry foundation models~\citep{cao2026vggtdet}, and NeRF-based pretraining has been
explored for autonomous driving~\citep{jeong2026nerp3d}. Our pretraining only requires occupancy and
color targets, which can also be obtained from other 3D representations such as Gaussian splats and
structured 3D latents~\citep{xiang2025trellis}.

\section{Method}
\label{sec:method}

\begin{figure*}[t]
  \centering
  \includegraphics[width=\textwidth]{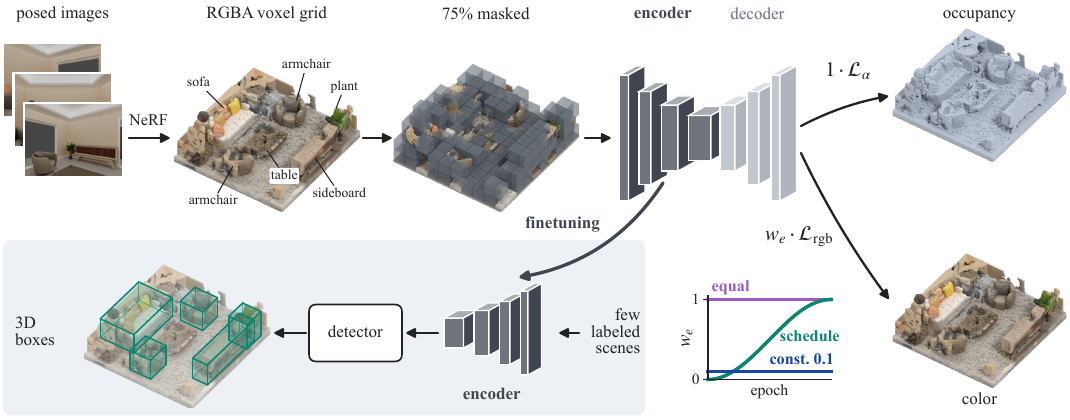}
  \caption{\textbf{Overview.} We train a NeRF on posed images of a scene, sample an RGBA voxel grid from it and
  mask $75\%$ of the grid. The encoder and decoder of NeRF-MAE reconstruct occupancy and color. The occupancy
  loss has weight $1$, and the color loss has weight $w_e$ (inset: equal weighting, the
  structure-first schedule and the constant weight of $0.1$). The pretrained encoder is then finetuned for 3D
  object detection on a few labeled scenes. The example shows the living room from \cref{fig:teaser}, a test scene
  that is not part of the pretraining data. The 3D boxes are predictions of the model pretrained with the
  structure-first schedule and finetuned with $10\%$ of the labels. Only predictions that match a ground-truth
  object are shown (\cref{fig:qualitative}).}
  \label{fig:pipeline}
\end{figure*}

\subsection{Preliminaries}
\cref{fig:pipeline} shows an overview. Following NeRF-RPN and
NeRF-MAE~\citep{hu2023nerfrpn,irshad2024nerfmae}, we represent each scene as an RGBA voxel grid
$X \in \mathbb{R}^{H \times W \times D \times 4}$, obtained from a trained NeRF by sampling color
$\mathbf{c} \in [0,1]^3$ and converting density to opacity $\alpha \in [0,1]$ at regular grid
positions. Since the grid is dense and regular, standard volumetric backbones can be applied
directly. We use the Swin-S 3D encoder and the masking strategy of
NeRF-MAE~\citep{liu2021swin,irshad2024nerfmae}. Unless
stated otherwise, all variants use the pretraining settings in \cref{tab:hparams}. These differ from
the official NeRF-MAE code in batch size, learning rate and weight decay, and
\cref{sec:experiments} also reports results with the official settings.

During pretraining, a fraction of the grid patches is masked, and the network reconstructs opacity
in the masked patches and color at all occupied voxels, both masked and visible. Let $\hat{\mathbf{c}}_v$ and
$\hat{\alpha}_v$ denote the predicted color and opacity at voxel $v$, $M$ the set of voxels in masked patches (without padding, Appendix~\ref{app:impl}), and $O = \{v : \alpha_v > \tau\}$ the set of occupied voxels for a small threshold
$\tau$. The two reconstruction losses are
\begin{align}
  \mathcal{L}_{\alpha} &= \frac{1}{|M|} \sum_{v \in M} (\hat{\alpha}_v - \alpha_v)^2 ,
  \label{eq:lalpha}\\
  \mathcal{L}_{\mathrm{rgb}} &= \frac{1}{|O|} \sum_{v \in O}
  \lVert \hat{\mathbf{c}}_v - \mathbf{c}_v \rVert_2^2 .
  \label{eq:lrgb}
\end{align}
Both losses, including the sets of voxels on which they are computed, follow
NeRF-MAE~\citep{irshad2024nerfmae}. Appendix~\ref{app:impl} gives $\tau$, the grid resolution and the density-to-opacity
conversion.

We refer to the opacity channel $\alpha$ as occupancy, since it mainly encodes where surfaces are.
Color, in contrast, also varies with texture and lighting and is therefore less directly related to
object location. 

\subsection{Weighting and Scheduling the Color Target}
We keep both losses and define the objective at epoch $e \in \{1, \dots, E\}$ as
\begin{equation}
  \mathcal{L}_e \;=\; \mathcal{L}_{\alpha} \;+\; w_e\,\mathcal{L}_{\mathrm{rgb}} .
  \label{eq:objective}
\end{equation}
For the constant weights and the schedules below, the weight of the occupancy loss is fixed to $1$.
\emph{Equal weighting}, the objective of NeRF-MAE, uses $w_e = 1$ at every epoch.

For \emph{constant weights}, we set $w_e = w$ at every epoch, with
$w \in \{0, 0.05, 0.1, 0.25, 0.384, 0.5, 1\}$. With $w = 0$, the network reconstructs occupancy
only, while color remains part of the encoder input. The value $0.5$ equals the mean weight of the
structure-first schedule below. The value $0.384$ is the mean weight of this schedule when each epoch is weighted by
its learning rate. It is lower than $0.5$, since the learning rate is small at the end of pretraining, when $w_e$ is large (Appendix~\ref{app:impl}).

\emph{Schedules} vary $w_e$ during pretraining. The structure-first schedule is a cosine schedule that
increases $w_e$ from $0$ to $1$,
\begin{equation}
  w_e \;=\; \frac{1}{2}\Big(1-\cos\Big(\pi\,\frac{e-1}{E-1}\Big)\Big),
  \label{eq:curriculum}
\end{equation}
so that $w_1 = 0$ and $w_E = 1$, i.e., pretraining starts with occupancy only and ends with equal
weighting. We evaluate three
other schedules. A linear schedule increases $w_e$ from $0$ to $1$, and a step schedule switches from
$0$ to $1$ after half of the epochs. A reverse schedule mirrors the structure-first schedule,
decreasing from $1$ to $0$. We propose two strategies (\emph{ours}): the structure-first schedule and the constant weight $w = 0.1$. With $10\%$ of the labels, $w = 0.1$ performs best
among the constant weights on the validation split (\cref{tab:val}), the test split and the unused training scenes (\cref{tab:ablation}).

\emph{Loss balancing.} Uncertainty weighting~\citep{kendall2018multitask} learns one weight per
target during pretraining. A balanced occupancy loss uses $w_e = 0$ and assigns
equal total weight to occupied and empty masked voxels in $\mathcal{L}_{\alpha}$. This compensates for the
sparsity of occupancy, since fewer than one third of the voxels have an opacity above $\tau$
(Appendix~\ref{app:impl}).

All schedules scale with the total number of epochs $E$. All runs use the one-cycle
learning-rate schedule of NeRF-MAE, so constant weights and schedules differ only in $w_e$.

\section{Experiments}
\label{sec:experiments}

\subsection{Setup}
\textbf{Protocol.} We follow the 3D object detection protocol of NeRF-RPN and
NeRF-MAE~\citep{hu2023nerfrpn,irshad2024nerfmae} on Front3D~\citep{fu2021front3d} and, for
cross-dataset transfer, on ScanNet~\citep{dai2017scannet}. Given the RGBA voxel grid of a scene, the
anchor-free head of NeRF-RPN, which extends FCOS~\citep{tian2019fcos} to 3D (FCOS head), predicts oriented 3D
bounding boxes from the encoder features. We report class-agnostic average precision at 3D IoU
thresholds of $0.25$ and $0.5$ (AP@25 and AP@50).  As in NeRF-MAE and other work on masked
pretraining in 3D~\citep{lin2024bevmae,min2023occupancymae}, we report results for different fractions of the labels. On ScanNet, we also evaluate semantic voxel labeling (Appendix~\ref{app:impl}), i.e., the
prediction of a class for each voxel.

\textbf{Pretraining data.} We pretrain on 3,260 scenes from the pretraining data of
NeRF-MAE~\citep{irshad2024nerfmae}, which combine Front3D~\citep{fu2021front3d},
Habitat-Matterport3D~\citep{ramakrishnan2021hm3d} and Hypersim~\citep{roberts2021hypersim}. The
NeRF of each scene is trained beforehand, and all variants use the same grids. The pretraining data
contain none of the Front3D detection scenes and no ScanNet scenes. As in NeRF-MAE, the masking ratio is $0.75$. We pretrain for
300 epochs unless stated otherwise.

\textbf{Finetuning.} Models trained from scratch and pretrained models differ only in the
initialization of the backbone. They share the optimizer, the learning-rate schedule and the
checkpoint selection on the validation split (Appendix~\ref{app:impl}). With the FCOS head, we use the same
hyperparameters for all label fractions. The Front3D detection split contains 122 training, 20
validation and 17 test scenes. As in the limited-scene
protocol of~\citet{hou2021csc}, we subsample whole scenes. We use the label fractions of NeRF-MAE, so $10\%$,
$25\%$ and $50\%$ of the labels correspond to 12, 30 and 61 scenes. We report results on the test scenes (136 objects). Since the
other 110, 92 and 61 training scenes are used neither for finetuning nor for checkpoint selection and are not part of the pretraining data, we also
evaluate on these \emph{unused scenes} (807, 673 and 446 objects).

\textbf{Implementation details.} For the results in \cref{tab:seeds,tab:ablation,tab:targets}, we pretrain the
encoder with three random seeds for the constant weights, the step schedule and the structure-first
schedule, and finetune each pretrained encoder with three to six seeds. We report the mean and standard
deviation over the pretraining seeds. For training from scratch and the remaining variants, we report
the mean and standard deviation over three finetuning runs. Appendix~\ref{app:results} lists the number of runs. We
pretrain on eight H200 GPUs. $\dagger$ denotes encoders that are pretrained separately on four A100
GPUs, on the same data and with the same batch size, and finetuned with three seeds unless stated
otherwise.

\textbf{Baselines.} We compare with training from scratch and with equal weighting, the objective
of NeRF-MAE. The equal-weighting baseline is pretrained with the same settings as the other variants. We also finetune the official NeRF-MAE
checkpoint~\citep{irshad2024nerfmae}, pretrained with equal weighting for 1200 epochs in a
different configuration, and report it in \cref{tab:budget} with our longer pretraining runs.

\subsection{Results and Q\&As}
Our experiments address the following questions.

\qhead{Q}{Do our weighting strategies improve label efficiency?}
\ans Yes. Both the constant weight of $0.1$ and the structure-first schedule outperform equal weighting
at every label fraction (\cref{tab:seeds}) and, on the test split, for all three pretraining seeds
(\cref{tab:paired}).\par\nobreak
\begin{table}[H]%
\vspace{3pt}
\centering
\footnotesize
\setlength{\tabcolsep}{2.2pt}
\begin{tabular}{l cccc}
\toprule
Pretraining & 10\% & 25\% & 50\% & 100\% \\
\midrule
\multicolumn{5}{l}{\emph{test split (17 scenes)}} \\
from scratch          & 0.105\,\scriptsize$\pm$.011 & 0.295\,\scriptsize$\pm$.009 & 0.344\,\scriptsize$\pm$.033 & 0.483\,\scriptsize$\pm$.047 \\
occupancy only        & 0.146\,\scriptsize$\pm$.022 & 0.277\,\scriptsize$\pm$.027 & 0.419\,\scriptsize$\pm$.025 & 0.550\,\scriptsize$\pm$.012 \\
equal weighting       & 0.109\,\scriptsize$\pm$.011 & 0.255\,\scriptsize$\pm$.018 & 0.421\,\scriptsize$\pm$.024 & 0.522\,\scriptsize$\pm$.016 \\
\constantrow
constant $w{=}0.1$    & \textbf{0.171}\,\scriptsize$\pm$.015 & \textbf{0.319}\,\scriptsize$\pm$.046 & 0.461\,\scriptsize$\pm$.007 & 0.578\,\scriptsize$\pm$.023 \\
\schedulerow
structure-first       & 0.149\,\scriptsize$\pm$.017 & 0.293\,\scriptsize$\pm$.012 & \textbf{0.485}\,\scriptsize$\pm$.028 & \textbf{0.580}\,\scriptsize$\pm$.020 \\
\midrule
\multicolumn{5}{l}{\emph{unused training scenes (110 / 92 / 61 scenes)}} \\
from scratch          & 0.114\,\scriptsize$\pm$.008 & 0.261\,\scriptsize$\pm$.015 & 0.339\,\scriptsize$\pm$.025 & -- \\
occupancy only        & 0.151\,\scriptsize$\pm$.017 & 0.300\,\scriptsize$\pm$.018 & 0.404\,\scriptsize$\pm$.025 & -- \\
equal weighting       & 0.112\,\scriptsize$\pm$.006 & 0.266\,\scriptsize$\pm$.015 & 0.391\,\scriptsize$\pm$.010 & -- \\
\constantrow
constant $w{=}0.1$    & \textbf{0.169}\,\scriptsize$\pm$.029 & \textbf{0.325}\,\scriptsize$\pm$.044 & 0.427\,\scriptsize$\pm$.006 & -- \\
\schedulerow
structure-first       & 0.151\,\scriptsize$\pm$.019 & 0.308\,\scriptsize$\pm$.024 & \textbf{0.428}\,\scriptsize$\pm$.008 & -- \\
\bottomrule
\end{tabular}
\caption{\textbf{Label efficiency on Front3D.} AP@50 for different label fractions after 300 epochs of
pretraining, on the test split and on the unused training scenes. The latter differ between the columns, and none remain with $100\%$ of the labels. Occupancy only means $w{=}0$, and equal weighting ($w{=}1$) is the objective of NeRF-MAE. $\pm$ denotes the standard deviation
over three pretraining seeds, and over three finetuning runs for training from scratch. Our strategies are marked in blue and green.}
\label{tab:seeds}
\end{table}

\begin{figure}[H]%
  \centering
  \includegraphics[width=\columnwidth]{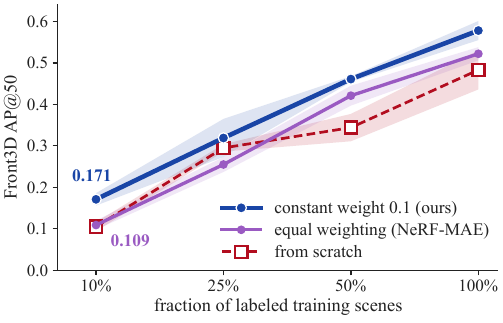}
  \caption{\textbf{Label efficiency on Front3D.} AP@50 on the test split for different fractions of labeled training scenes. A
  constant color weight of $0.1$ outperforms equal weighting and training from scratch at every fraction.
  Shaded areas denote the standard deviations from \cref{tab:seeds}, which also reports the structure-first
  schedule.}
  \label{fig:lowlabel}
\end{figure}

\begin{figure*}[t]
  \centering
  \includegraphics[width=\textwidth]{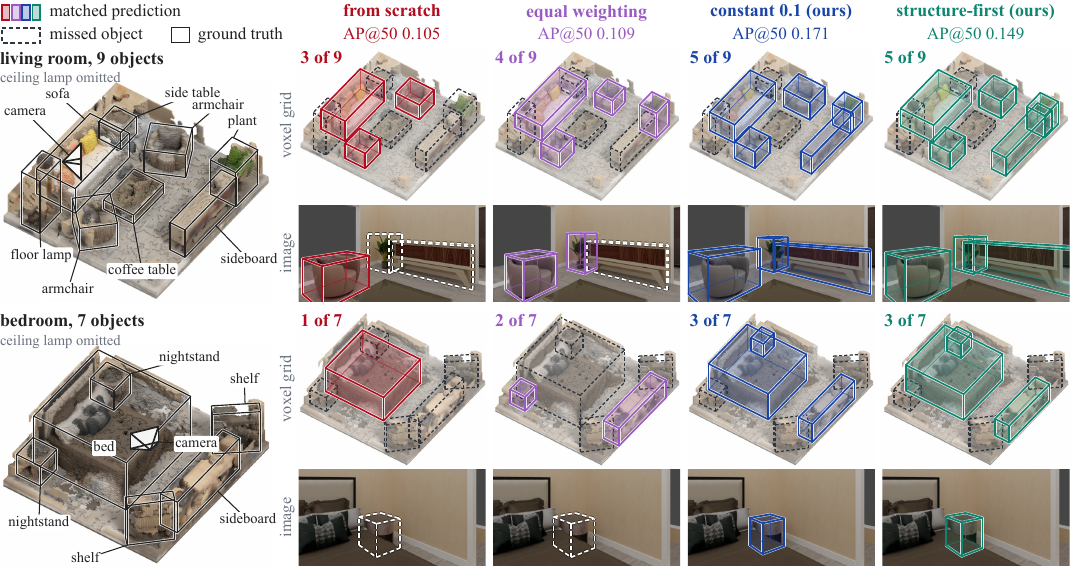}
  \caption{\textbf{Qualitative results on Front3D with $10\%$ of the labels.} In these examples, the models
  pretrained with our two strategies detect the sideboard in the living room and the nightstand visible in the
  bedroom image, which the other two models miss. The AP@50 from \cref{tab:seeds} is given below each method name.
  Each test scene is shown as a voxel grid from above (left: ground-truth boxes) and in a posed image from the marked
  camera. Filled boxes denote predictions that match a ground-truth object at IoU $0.5$ (others are not drawn), and
  dashed boxes denote missed objects. Appendix~\ref{app:results} describes which runs and boxes are shown, and
  \cref{fig:qualsuppfront} shows two more scenes.}
  \label{fig:qualitative}
\end{figure*}

\noindent On the test split with $10\%$ of the labels, our two strategies achieve $0.171$ and $0.149$ AP@50, relative
improvements of $57\%$ and $37\%$ over equal weighting ($0.109$), which is on par with training from
scratch ($0.105$). With $25\%$, only the constant weight of $0.1$ improves over training from scratch
($0.319$ vs.\ $0.295$, \cref{fig:lowlabel}). The schedule is on par with training from scratch ($0.293$), and
equal weighting is worse ($0.255$). \cref{fig:qualitative} shows qualitative examples for two test scenes with $10\%$ of the labels.

Both strategies also outperform equal weighting on the unused scenes. AP@50 with $10\%$ of the labels improves from $0.112$ to
$0.169$ and $0.151$, and the $95\%$ confidence intervals of the differences exclude zero at all three label fractions (\cref{tab:heldout}). On these scenes, the
schedule also improves over training from scratch with $25\%$ of the labels ($0.308$ vs.\ $0.261$). On the validation split, both strategies also outperform equal weighting on average at every fraction (\cref{tab:val}).

\qhead{Q}{Does the timing of color supervision matter?}
\ans Yes, with $100\%$ of the labels. The schedule outperforms a constant weight equal to its mean
($0.580$ vs.\ $0.541$).

\begin{figure}[t]
  \centering
  \includegraphics[width=\columnwidth]{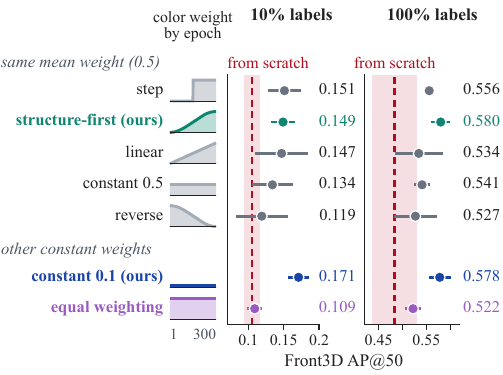}
  \caption{\textbf{Effect of the timing of color supervision.} AP@50 on the Front3D test split for five variants with the same mean color weight of $0.5$, ordered by their weight in the first third of
  pretraining, and for the constant weights $0.1$ and $1$. The plots on the left show the color weight ($0$
  to $1$) by epoch. Error bars denote the standard deviations from \cref{tab:ablation}, and the dashed lines and
  bands show training from scratch (mean and standard deviation).}
  \label{fig:earlyweight}
\end{figure}

\cref{tab:ablation} compares seven constant weights and four schedules. Five of these
variants have the same mean weight of $0.5$ (\cref{fig:earlyweight}). With $100\%$ of the labels, the
structure-first and the step schedule, which have the lowest color weight in the first third of pretraining,
achieve the highest AP@50 among them ($0.580$ and $0.556$). The reverse schedule, which has the highest color weight in this
period, achieves the lowest AP@50 ($0.527$). The same holds on the validation split (\cref{tab:val}).
The linear schedule, whose color weight increases from the first epoch on, performs similarly to the constant weight of $0.5$ ($0.534$ vs.\ $0.541$).
Across all eleven variants, AP@50 is more strongly correlated with the mean color weight in this period than with
the mean over all epochs. This holds on both the test (Spearman $\rho=-0.41$ vs.\ $0.03$) and the validation split
($-0.66$ vs.\ $-0.49$).

\suppressfloats[t]

\suppressfloats[t]\begin{table}[!t]
\centering
\footnotesize
\setlength{\tabcolsep}{3.5pt}
\begin{tabular}{l ccc}
\toprule
 & \multicolumn{2}{c}{10\% labels} & 100\% labels \\
\cmidrule(lr){2-3}\cmidrule(lr){4-4}
Pretraining objective & Test & Unused & Test \\
\midrule
from scratch                      & 0.105\,\scriptsize$\pm$.011 & 0.114\,\scriptsize$\pm$.008 & 0.483\,\scriptsize$\pm$.047 \\
\midrule
\multicolumn{4}{l}{\emph{constant weights}} \\
$w{=}1$ (equal weighting)         & 0.109\,\scriptsize$\pm$.011 & 0.112\,\scriptsize$\pm$.006 & 0.522\,\scriptsize$\pm$.016 \\
$w{=}0.5$                         & 0.134\,\scriptsize$\pm$.029 & 0.141\,\scriptsize$\pm$.040 & 0.541\,\scriptsize$\pm$.016 \\
$w{=}0.384$                       & 0.144\,\scriptsize$\pm$.007 & 0.149\,\scriptsize$\pm$.006 & 0.535\,\scriptsize$\pm$.050 \\
$w{=}0.25$                        & 0.142\,\scriptsize$\pm$.014 & 0.150\,\scriptsize$\pm$.022 & 0.521\,\scriptsize$\pm$.016 \\
\constantrow
$w{=}0.1$                         & \textbf{0.171}\,\scriptsize$\pm$.015 & \textbf{0.169}\,\scriptsize$\pm$.029 & 0.578\,\scriptsize$\pm$.023 \\
$w{=}0.05$                        & 0.137\,\scriptsize$\pm$.019 & 0.144\,\scriptsize$\pm$.009 & 0.512\,\scriptsize$\pm$.035 \\
$w{=}0$ (occupancy only)          & 0.146\,\scriptsize$\pm$.022 & 0.151\,\scriptsize$\pm$.017 & 0.550\,\scriptsize$\pm$.012 \\
\midrule
\multicolumn{4}{l}{\emph{schedules}} \\
\schedulerow
structure-first                   & 0.149\,\scriptsize$\pm$.017 & 0.151\,\scriptsize$\pm$.019 & \textbf{0.580}\,\scriptsize$\pm$.020 \\
step ($0\to1$ at $E/2$)           & 0.151\,\scriptsize$\pm$.023 & 0.136\,\scriptsize$\pm$.030 & 0.556\,\scriptsize$\pm$.006 \\
linear ($0\to1$)                  & 0.147\,\scriptsize$\pm$.038 & 0.123\,\scriptsize$\pm$.018 & 0.534\,\scriptsize$\pm$.050 \\
reverse ($1\to0$)                 & 0.119\,\scriptsize$\pm$.037 & 0.111\,\scriptsize$\pm$.049 & 0.527\,\scriptsize$\pm$.045 \\
\bottomrule
\end{tabular}
\caption{\textbf{Comparison of color weights and schedules.} Front3D AP@50 on the test split and on the unused training scenes after 300 epochs of pretraining.
$\pm$ denotes the standard deviation over pretraining seeds (scratch, linear and reverse: over finetuning runs). Our strategies are marked in blue and green.}
\label{tab:ablation}
\end{table}

The structure-first schedule also outperforms the constant weight of $0.384$ ($0.535$), its
learning-rate-weighted mean, with $100\%$ of the labels. The much lower constant weight of $0.1$
achieves $0.578$, so keeping the color weight low throughout pretraining can be as effective as keeping it
low only at the start.

With $10\%$ of the labels, the five variants with the same mean weight achieve $0.119$ to $0.151$ (test split) and $0.111$ to $0.151$ (unused scenes), and the differences are
similar in size to the standard deviations. Across all eleven variants, AP@50 is again negatively correlated with the color weight, but
the correlation is stronger for the first third of pretraining only on the test split
($\rho=-0.72$ vs.\ $-0.30$; validation split: $-0.55$ vs.\ $-0.82$; unused scenes: $-0.51$ vs.\ $-0.66$). With few labels, we therefore cannot separate
the effects of the timing and the amount of color supervision.

\qhead{Q}{What does each reconstruction target contribute?}
\ans With $10\%$ and $100\%$ of the labels, occupancy accounts for most of the gain over training from scratch (\cref{tab:targets}). Color improves AP@50 further with a weight of $0.1$.
\suppressfloats[t]\begin{table}[t]
\centering
\footnotesize
\setlength{\tabcolsep}{3.5pt}
\begin{tabular}{l ccc}
\toprule
 & \multicolumn{2}{c}{10\% labels} & 100\% labels \\
\cmidrule(lr){2-3}\cmidrule(lr){4-4}
Pretraining objective & Test & Unused & Test \\
\midrule
from scratch                      & 0.105\,\scriptsize$\pm$.011 & 0.114\,\scriptsize$\pm$.008 & 0.483\,\scriptsize$\pm$.047 \\
\midrule
\multicolumn{4}{l}{\emph{from \cref{tab:ablation}}} \\
$w{=}0$ (occupancy only)          & 0.146\,\scriptsize$\pm$.022 & 0.151\,\scriptsize$\pm$.017 & 0.550\,\scriptsize$\pm$.012 \\
\constantrow
$w{=}0.1$                         & \textbf{0.171}\,\scriptsize$\pm$.015 & \textbf{0.169}\,\scriptsize$\pm$.029 & 0.578\,\scriptsize$\pm$.023 \\
$w{=}1$ (equal weighting)         & 0.109\,\scriptsize$\pm$.011 & 0.112\,\scriptsize$\pm$.006 & 0.522\,\scriptsize$\pm$.016 \\
\schedulerow
structure-first                   & 0.149\,\scriptsize$\pm$.017 & 0.151\,\scriptsize$\pm$.019 & \textbf{0.580}\,\scriptsize$\pm$.020 \\
\midrule
\multicolumn{4}{l}{\emph{loss balancing}} \\
uncertainty weighting             & 0.119\,\scriptsize$\pm$.034 & 0.085\,\scriptsize$\pm$.035 & 0.507\,\scriptsize$\pm$.019 \\
balanced loss ($w{=}0$)           & 0.141\,\scriptsize$\pm$.058 & 0.142\,\scriptsize$\pm$.069 & 0.569\,\scriptsize$\pm$.054 \\
\midrule
\multicolumn{4}{l}{\emph{target and input ablations}} \\
shuffled target                   & 0.078\,\scriptsize$\pm$.050 & 0.046\,\scriptsize$\pm$.018 & 0.432\,\scriptsize$\pm$.016 \\
zero input ($w{=}0$)              & 0.004\,\scriptsize$\pm$.005 & 0.002\,\scriptsize$\pm$.002 & 0.456\,\scriptsize$\pm$.013 \\
zero input, balanced loss         & 0.057\,\scriptsize$\pm$.074 & 0.037\,\scriptsize$\pm$.046 & 0.402\,\scriptsize$\pm$.037 \\
\bottomrule
\end{tabular}
\caption{\textbf{Contribution of each reconstruction target.} Front3D AP@50 on the test split and on the unused training scenes after 300 epochs of pretraining. In the
last group, the occupancy target of the structure-first schedule is randomly shuffled across voxels, or the encoder
input is set to zero. $\pm$ denotes the standard deviation over pretraining seeds (variants from \cref{tab:ablation}) or
finetuning runs (others).}
\label{tab:targets}
\end{table}

Pretraining with occupancy only ($w{=}0$) achieves
$0.146$ AP@50 with $10\%$ of the labels and $0.550$ with $100\%$, compared with $0.105$ and $0.483$ for
training from scratch. Equal weighting is on par with or worse than $w{=}0$ at every label fraction (\cref{tab:seeds}).
Among the constant weights in \cref{tab:ablation}, only $w{=}0.1$ improves over $w{=}0$
($0.171$ and $0.578$). It also outperforms $w{=}0$ with $25\%$ and $50\%$ of the labels, by about $0.04$ on the test split and $0.02$ on the unused scenes. With $10\%$ of the labels, $w{=}0.1$ is the best constant weight on the unused scenes and on the validation split as well, but its gain over $w{=}0$ is smaller there. The exception is the validation split with $100\%$ of the labels, where $w{=}0$ is better (\cref{tab:val}).

The balanced occupancy loss, which assigns equal total weight to occupied and
empty voxels, performs similarly to $w{=}0$, as does the structure-first schedule with $10\%$ of the labels. Uncertainty weighting, which learns one weight per target, does not lead
to a low color weight: the weight converges to about $0.7$ times the
occupancy weight, and AP@50 is similar to or lower than that of equal weighting.

\begin{figure*}[t]
  \centering
  \includegraphics[width=\textwidth]{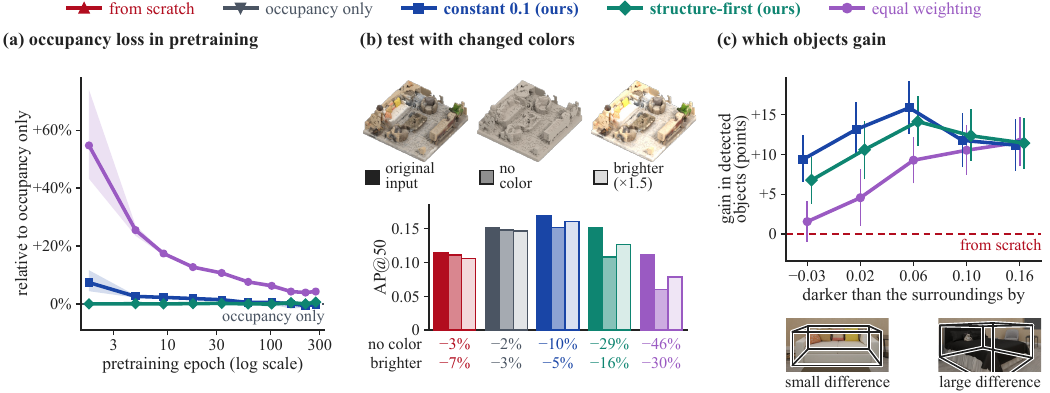}
  \caption{\textbf{Effect of a low color weight on pretraining and on the finetuned detector.} (a)~Occupancy loss during pretraining relative to
  that of occupancy only ($w{=}0$). Each run is compared with the $w{=}0$ run with the same pretraining seed. Lines show the mean over three
  seeds and bands the range. (b)~AP@50 on the unused training scenes with $10\%$ of the labels, for the original input and for two inputs with changed colors. No color: all voxels
  have the mean color of the occupied voxels. Brighter: all colors are multiplied by $1.5$ (values above $1$ are set to $1$). The numbers below the bars are the relative
  changes. The pretrained models are sorted by the mean color weight during pretraining. (c)~Gain over training from scratch in the share of detected objects (IoU of $0.25$, unused training scenes, five subsets with
  $10\%$ of the labels). The objects are sorted by how much darker they are than their surroundings (brightness from $0$ to $1$) and split into five groups of nearly equal size. The horizontal axis
  shows the median of each group (negative: lighter than the surroundings), and the two images are examples. Error bars denote $95\%$ bootstrap confidence intervals over houses (each of which can contain several scenes).}
  \label{fig:lowweight}\vspace{2pt}
\end{figure*}

When we randomly shuffle the occupancy target across voxels while using the structure-first schedule, the gain over training from scratch disappears: AP@50 is lower than that of training from scratch with $10\%$ and $100\%$ of the labels. Shuffling preserves the
distribution of occupancy values, but it also changes the voxels on which the color loss is computed
(\cref{eq:lrgb}), so it affects both targets. When we set the encoder input to zero, so that occupancy has to be predicted from
position alone, AP@50 with $10\%$ of the labels is again lower than that of training from scratch, with and
without the balanced occupancy loss. Encoders pretrained with the shuffled target or zero input
also perform worse than the others under linear probing (Appendix~\ref{app:results}).

\qhead{Q}{What does a low color weight change?}
\ans Compared with equal weighting, the encoder learns occupancy faster, and the finetuned detector relies less on color (\cref{fig:lowweight}).

We compare the occupancy loss with that of pretraining with occupancy only ($w{=}0$). On average, equal weighting increases it by $21\%$ in the first $30$ epochs and
by $4\%$ in the last $30$. With the constant weight of $0.1$, the difference is $3\%$ and $0\%$, and with the structure-first schedule, it is at most $1\%$ in both periods,
although the color weight is close to $1$ at the end. Both strategies still learn to reconstruct color: over the last $30$ epochs, the color loss is only $8\%$ (constant weight) and $3\%$ (schedule) higher than with equal weighting.
A possible reason for the slower learning of occupancy is the size of the gradients. The gradient of the color loss with respect to the encoder is on average
$13$ times as large as that of the occupancy loss after $50$ and $100$ epochs with equal weighting. For $w{=}0.1$, the gradient of the weighted color loss is only $1.1$ times as large (Appendix~\ref{app:results}).

To test how much the detectors rely on color, we change only the input of the finetuned models (\cref{tab:input}). We first give all voxels the mean color of the occupied voxels and leave the opacities unchanged.
AP@50 on the unused scenes with $10\%$ of the labels then decreases by $46\%$ for equal weighting, $29\%$ for the schedule and $10\%$ for the constant weight of $0.1$.
For $w{=}0$ and training from scratch, it decreases by only $2\%$ and $3\%$. Without color, equal weighting is therefore worse than training from scratch ($0.060$ vs.\ $0.111$), the schedule is on par with it ($0.108$),
and the constant weight of $0.1$ is still better ($0.152$). The decrease grows with $w$, and with $25\%$ and $50\%$ of the labels, it is also largest for equal weighting (\cref{tab:reliance}).

The color information that the detectors use is mainly brightness. Converting the colors to gray, which keeps the brightness, decreases AP@50 by only $1$--$4\%$ (\cref{tab:input}). Inverting the brightness decreases it by $82\%$ for equal weighting,
$53\%$ for the schedule and $22\%$ for the constant weight of $0.1$. Equal weighting is also less robust to a change in the brightness of the whole scene. When we multiply all colors by $0.5$, AP@50 decreases by $22\%$ for equal weighting and $15\%$ for the schedule and increases by $2\%$ for the constant weight of $0.1$. When we multiply them by $1.5$, it decreases by $30\%$, $16\%$ and $5\%$, respectively.
In contrast, when we halve the opacities, AP@50 decreases by a similar amount ($42$--$47\%$) for all four pretrained models, including $w{=}0$.

Most objects ($82\%$) are darker than their surroundings, so darkness is a cue for objects. Equal weighting mainly helps to detect such objects, while the constant weight of $0.1$ also helps to detect lighter ones (\cref{fig:lowweight}(c)). To show this, we sort the objects by how much darker they are than their surroundings and split them into five groups of nearly equal size (Appendix~\ref{app:results}).
Compared with training from scratch, equal weighting increases the share of detected objects (at an IoU of $0.25$) by $12$ percentage points
in the group with the largest difference. In the group with the smallest difference, whose objects are mostly lighter than their surroundings, the gain is only $2$ points. With the constant weight of $0.1$, the gain is $9$ to $16$ points in all five groups. Without color (only the $10\%$ subset of \cref{tab:seeds}), the share for equal weighting decreases by $16$ points in each of
the two groups with the largest difference, but by only $2$ points in the group with the smallest.

Our strategies also predict more accurate boxes than equal weighting. We compare the objects that a strategy and equal weighting both detect (original colors, unused scenes, $10\%$ of the labels, IoU of $0.25$, Appendix~\ref{app:results}). Their mean IoU is
$0.511$ for the constant weight and $0.505$ for the schedule, compared with $0.487$ for equal weighting.

Finally, we also finetune without color, on grids in which all voxels have the mean color of the occupied voxels ($10\%$ of the labels, \cref{tab:ftflat}, Appendix~\ref{app:results}).
On the unused scenes, training from scratch then improves from $0.114$ to $0.152$ AP@50, so color hurts when we train from scratch with few labels.
This is not the case after pretraining with the constant weight of $0.1$ or with $w{=}0$, which achieve $0.163$ and $0.153$ with color and $0.152$ and $0.150$ without color for the same seeds.
The difference between $w{=}0.1$ and equal weighting decreases from $0.052$ to $0.026$ in AP@50 ($95\%$ confidence interval $[-0.006, 0.060]$) and from $0.079$ to $0.037$ in AP@25 ($[-0.001, 0.074]$) when we finetune without color.
The reliance of the detector on color thus seems to explain about half of this difference.

\qhead{Q}{Does the gain over equal weighting hold for other labeled scenes and pretraining settings?}
\ans Mostly, but it is small or absent with the learning rate of the NeRF-MAE checkpoint and few labels (\cref{tab:robust}). On each of four additional random $10\%$ subsets of the labeled scenes, our two strategies
outperform equal weighting ($0.162$ and $0.144$ vs.\ $0.114$ AP@50 on average).
\suppressfloats[t]\begin{table}[t]
\centering
\footnotesize
\setlength{\tabcolsep}{1.9pt}
\begin{tabular}{l ccc ccc ccc}
\toprule
 & \multicolumn{3}{c}{10\% labels} & \multicolumn{3}{c}{25\% labels} & \multicolumn{3}{c}{100\% labels} \\
\cmidrule(lr){2-4}\cmidrule(lr){5-7}\cmidrule(lr){8-10}
Setting & {\scriptsize Equal} & {\scriptsize $0.1$} & {\scriptsize Sched.} & {\scriptsize Equal} & {\scriptsize $0.1$} & {\scriptsize Sched.} & {\scriptsize Equal} & {\scriptsize $0.1$} & {\scriptsize Sched.} \\
\midrule
default & .109 & \textbf{.171} & .149 & .255 & \textbf{.319} & .293 & .522 & .578 & \textbf{.580} \\
random subsets & .114 & \textbf{.162} & .144 & -- & -- & -- & -- & -- & -- \\
LR $10^{-4}$ & .135 & \textbf{.200} & .193 & .307 & .327 & \textbf{.354} & .508 & \textbf{.544} & .523 \\
LR $3\times10^{-4}$ & .228 & \textbf{.245} & .239 & .401 & \textbf{.424} & .386 & .570 & \textbf{.617} & .605 \\
\bottomrule
\end{tabular}
\caption{\textbf{Other subsets of labeled scenes and pretraining settings.} Front3D AP@50 on the test split for equal weighting, the constant weight of $0.1$ and the structure-first schedule. Default: \cref{tab:seeds}. Random subsets: mean over
four additional random subsets (\cref{tab:subsets}). For the last two rows, we use the official settings of NeRF-MAE, i.e., a
batch size of $32$, a weight decay of $10^{-3}$ and the learning rate (LR) of the code ($10^{-4}$) or the checkpoint ($3\times10^{-4}$), and pretrain one encoder per variant, except for equal weighting and $w{=}0.1$ with $3\times10^{-4}$ (three encoders).
With the pretraining seed of the schedule, equal weighting with $3\times10^{-4}$ achieves $0.216$, $0.393$ and $0.570$ ($10\%$, $25\%$ and $100\%$ labels).}
\label{tab:robust}
\end{table}

We also pretrain for 300 epochs with the batch size, weight decay and learning rate of NeRF-MAE. Its code and its checkpoint use different learning rates ($10^{-4}$ and $3\times10^{-4}$), both lower than ours ($10^{-3}$).
With $10^{-4}$, both strategies outperform equal weighting with $10\%$, $25\%$ ($w{=}0.1$: by only $0.020$) and $100\%$ of the labels. Equal weighting performs better with $3\times10^{-4}$ than with $10^{-4}$ and with our default settings. The gain of $w{=}0.1$ is then
only $0.016$ with $10\%$ and $0.023$ with $25\%$ of the labels, and in each case, it is negative for one of the three pretraining seeds (Appendix~\ref{app:results}). With $100\%$, it is $0.047$ and positive for all three seeds.
Compared with equal weighting with the same pretraining seed, the schedule improves AP@50 by $0.023$ with $10\%$ and by $0.035$ with $100\%$ of the labels but not with $25\%$ ($0.386$ vs.\ $0.393$).
For both learning rates of NeRF-MAE, the detector again relies most on color after pretraining with equal weighting. Removing the color at test time decreases its AP@50 with $10\%$ of the labels on the unused scenes by $54\%$ ($10^{-4}$) and
$57\%$ ($3\times10^{-4}$), compared with $17\%$ and $27\%$ for $w{=}0.1$ (\cref{tab:lr}).

After 1200 epochs with the default settings, the structure-first schedule outperforms equal weighting with $10\%$,
$25\%$ and $50\%$ of the labels, while with $100\%$ there is no clear difference (\cref{tab:budget}). On the unused scenes with $10\%$ of the labels, both strategies also outperform equal weighting on the additional subsets and with a learning rate of $10^{-4}$, and so does the schedule after 1200 epochs (\cref{tab:heldout}).

\qhead{Q}{Does the gain hold for another detection head?}
\ans Yes, for the schedule with $50\%$ of the labels (\cref{tab:heads}).\par\nobreak
\begin{table}[H]%
\centering
\footnotesize
\setlength{\tabcolsep}{6pt}
\begin{tabular}{l ccc}
\toprule
Detection head & Scratch & Equal$^\dagger$ & Structure-first$^\dagger$ \\
\midrule
FCOS          & 0.344\,\scriptsize$\pm$.033 & 0.425\,\scriptsize$\pm$.051 & \textbf{0.497}\,\scriptsize$\pm$.006 \\
anchor-based  & 0.155\,\scriptsize$\pm$.014 & 0.168\,\scriptsize$\pm$.028 & \textbf{0.200}\,\scriptsize$\pm$.008 \\
\bottomrule
\end{tabular}
\caption{\textbf{Detection heads.} Front3D test AP@50 with $50\%$ of the labels for training from scratch, equal weighting
and the structure-first schedule. $\pm$ denotes the standard deviation over three finetuning runs. $\dagger$ denotes encoders
pretrained separately on four A100s.}
\label{tab:heads}
\end{table}

\noindent We finetune the same pretrained encoders
(marked with $\dagger$) with the FCOS head and with the anchor-based head of NeRF-RPN. With the latter, the
structure-first schedule again achieves the highest AP@50 ($0.200$), followed by equal weighting ($0.168$) and training from scratch
($0.155$). The anchor-based head requires more labels than the FCOS head: with $25\%$, AP@50
is below $0.08$ for all three models. Their ranking is reversed, but the differences are smaller than the
standard deviation for the schedule (Appendix~\ref{app:results}).

\qhead{Q}{Does pretraining transfer to real-world scenes?}
\ans Yes. On ScanNet with $100\%$ of the labels, pretraining improves AP@25 from $0.473$ to
$0.518$--$0.523$ and the mIoU of semantic voxel labeling over 20 classes from $0.124$ to
$0.183$--$0.191$ (\cref{tab:scannet}).
\par\nobreak
\begin{table}[H]%
\centering
\footnotesize
\setlength{\tabcolsep}{3.2pt}
\begin{tabular}{l cccc}
\toprule
Labels & Scratch & Equal & $w{=}0.1$ & Structure-first \\
\midrule
\multicolumn{5}{l}{\emph{detection (AP@25 / AP@50)}} \\
100\%              & .473/.106 & .519/.141 & .518/.150 & .523/.143 \\
50\%$^\dagger$     & .331/.028 & .408/.062 & -- & .441/.045 \\
25\%$^\dagger$     & .216/.003 & .272/.007 & -- & .301/.012 \\
10\%$^\dagger$     & .102/.002 & .089/.002 & -- & .107/.002 \\
\midrule
\multicolumn{5}{l}{\emph{semantic voxel labeling (mIoU, 20 classes)}} \\
100\%              & .124 & .187 & .183 & .191 \\
10\%               & .085 & .101 & .108 & .107 \\
\bottomrule
\end{tabular}
\caption{\textbf{Transfer to ScanNet.} We compare training from scratch, equal weighting, the constant weight of
$0.1$ and the structure-first schedule. Results are averaged over three finetuning runs of one encoder (six runs for
detection from scratch with $100\%$ of the labels; --: not evaluated). $\dagger$ denotes results with encoders
pretrained separately on four A100 GPUs.}
\label{tab:scannet}
\end{table}

The gains over training from scratch are similar for equal weighting and our two
weighting strategies. Pretraining also improves mIoU with $10\%$ of the labels. On the validation split, the gains in
mIoU are similar, while AP@25 with $100\%$ of the labels improves only with equal weighting and the constant weight of $0.1$ (Appendix~\ref{app:results}).

For detection with fewer labels, we compare equal weighting and the structure-first schedule on the test split. AP@25 with $25\%$ and $50\%$ of the labels is highest for the schedule and lowest for training from scratch
(\cref{tab:scannet}). \cref{fig:qualsuppscannet} in the appendix shows examples with $50\%$ of
the labels. AP@50 is below $0.07$ with both fractions, and
neither pretrained model is consistently better. With $10\%$ of the labels (six scenes), AP@50 is $0.002$ for all
models.

On ScanNet with $100\%$ of the labels, the detector also relies most on color after pretraining with equal weighting. Without color at test time, its AP@50 decreases by $59\%$ on the test split and by $45\%$ on the validation split. For the schedule, the decrease is $42\%$ and $33\%$, and for the constant weight of $0.1$, it is $32\%$ and $27\%$ (\cref{tab:scannetcolor}, Appendix~\ref{app:results}).
With the original colors, however, the three pretrained models perform similarly on the test split, so a stronger reliance on color does not always lead to a lower AP.

\smallskip \noindent\textbf{Discussion.} Among the variants in \cref{tab:seeds,tab:ablation}, those with
the highest AP@50 on Front3D use a low color weight early in pretraining, when the color loss interferes most with
learning occupancy (\cref{fig:lowweight}(a)). On Front3D, a low color weight also reduces the reliance of the detector on color with $10\%$, $25\%$ and $50\%$ of the labels (\cref{tab:reliance}) and with all three learning rates (\cref{tab:lr}). Of our two strategies, the constant weight of
$0.1$ achieves a higher AP@50 with $10\%$ of the labels, but its value has to be tuned, since $0.05$ and
$0.25$ perform similarly to equal weighting with $100\%$ of the labels. The structure-first schedule has no
weight to tune, but its AP@50 depends on its shape (\cref{tab:ablation}). With $100\%$ of the labels, its AP@50 is similar to that of the constant weight on the test split and lower on validation.

\section{Limitations}
\label{sec:limitations}
The color weight affects detection with $100\%$ of the labels on Front3D but not on the test split of ScanNet, where
equal weighting and our two weighting strategies perform similarly (\cref{tab:scannet}). Our pretraining data contain no
ScanNet scenes, and it is unclear whether the color weight has an effect on ScanNet when
pretraining includes such scenes.

The Front3D validation and test splits contain only 20 and 17 scenes. With our default settings, the gain of our two strategies over
equal weighting holds on both splits at every label fraction and, with $10\%$, $25\%$ and $50\%$ of the labels, on the unused training scenes. With $100\%$ of the labels, no such
scenes remain. Smaller differences, such as the difference
between the two strategies with $50\%$ of the labels, are not consistent across the splits (Appendix~\ref{app:results}).

The official NeRF-MAE checkpoint ($1200$ epochs, equal weighting) outperforms the 300-epoch encoders in \cref{tab:seeds} at every label fraction
(\cref{tab:budget}). With the batch size, learning rate and weight decay of this checkpoint, the constant weight of $0.1$ needs only 300 epochs to achieve a
similar AP@50 with $100\%$ of the labels ($0.617$ vs.\ $0.615$). Its AP@50 with $10\%$ remains lower than that of the checkpoint ($0.245$ vs.\ $0.296$),
and its gain over equal weighting is then small (\cref{tab:robust}). We leave pretraining with a low color weight over the full NeRF-MAE training schedule
to future work.

Our experiments are limited to indoor scenes, where the room layout is informative about object
locations. It remains an open question whether a low color weight also helps on object-centric data,
where appearance is more informative about the category.

\section{Conclusion}
\label{sec:conclusion}
We have shown that a low color weight, which emphasizes structure over appearance,
improves detection on radiance grids with few labels. On Front3D with our default settings and $10\%$ of
the labels, a constant color weight of $0.1$ and a structure-first schedule improve AP@50 from $0.109$
with equal weighting to $0.171$ and $0.149$. With these settings, both also outperform equal weighting with
$25\%$, $50\%$ and $100\%$, and the constant weight of $0.1$ makes the finetuned detector more robust to changes in brightness. A low color weight also reduces the reliance of the detector on color. The same strategies could be applied to other 3D representations with multiple signals, e.g.,
Gaussian splats (geometry and color) or LiDAR points (coordinates and reflectance).

\section*{Acknowledgments}
We used ABCI 3.0 provided by AIST and AIST Solutions with support from ``ABCI 3.0 Development Acceleration Use''.

{
    \small
    \bibliographystyle{ieeenat_fullname}
    \bibliography{main}
}

\appendix
\raggedbottom

\section{Implementation Details}
\label{app:impl}

\paragraph{Training configuration.}
\cref{tab:hparams} lists the pretraining and finetuning hyperparameters. All models use the Swin-S 3D
backbone of NeRF-MAE.

\begin{table}[h]
\centering
\small
\begin{tabular}{lcc}
\toprule
 & Pretraining & Finetuning \\
\midrule
optimizer        & AdamW~\citep{loshchilov2019adamw} & AdamW \\
maximum learning rate & $1\times10^{-3}$ & $1\times10^{-4}$ \\
weight decay     & 0 & $1\times10^{-3}$ \\
batch size       & 16 & 2 \\
epochs           & 300 (\cref{tab:budget}) & 1000 \\
masking ratio    & 0.75 & --- \\
learning-rate schedule & one-cycle & one-cycle \\
gradient clipping & 0.1 & 0.1 \\
checkpoint       & final epoch & best val.\ AP@50 \\
\bottomrule
\end{tabular}
\caption{\textbf{Pretraining and finetuning hyperparameters.} The finetuning settings are for the FCOS
head and are the same for models trained from scratch and pretrained models.}
\label{tab:hparams}
\end{table}

\paragraph{Color weight.}
The weight $w_e$ is updated once per epoch. The constant $0.384$ is the learning-rate-weighted mean of the
structure-first schedule (\cref{eq:curriculum}),
$\sum_e \eta_e w_e / \sum_e \eta_e$, where $\eta_e$ is the mean learning rate of epoch $e$.

\paragraph{Grid input and masking.}
Each scene grid is resampled such that its longest side has $160$ voxels while preserving the aspect
ratio, e.g., $151 \times 160 \times 121$ voxels with four channels (RGB and opacity). During pretraining, it is padded with zeros to $160^3$ voxels, and the occupancy loss is not computed on the padded voxels. For all data
except ScanNet, density $\sigma$ is converted to opacity by
$\alpha = \mathrm{clip}\!\left(1 - e^{-e^{\sigma}/100},\, 0,\, 1\right)$. The ScanNet grids are
obtained from NeRFs with depth priors and a ReLU density activation, for which we use
$\alpha = \mathrm{clip}\!\left(1 - e^{-\max(\sigma,0)/100},\, 0,\, 1\right)$. Both conversions follow
the official NeRF-RPN and NeRF-MAE code. On a sample of 40 Front3D scenes, the mean opacity is $0.085$,
and $31\%$ of the voxels have an opacity above the threshold $\tau = 0.01$.

Masking is applied after patch partition. Each encoder token covers a patch of $4 \times 4 \times 4$
voxels, and we mask blocks of $4 \times 4 \times 4$ tokens, i.e., $16^3$ voxels. At every iteration, each block is masked independently with probability $0.75$, and the scenes on the same GPU share one mask. Masked tokens are replaced by a learned mask
token and are not dropped, so the encoder always processes the full token grid. The decoder is
discarded after pretraining.

\paragraph{Data augmentation.}
We use the data augmentation of the NeRF-MAE code. During pretraining and finetuning for detection, each scene is
rotated by $90^\circ$ about the vertical axis and flipped along each horizontal axis, each with
probability $0.5$. During finetuning, with probability $0.5$, it is also rotated by a random angle within
$\pm 10^\circ$ and scaled by $1/s$, where $s$ is drawn uniformly from $[0.9, 1.1]$. Evaluation and semantic voxel labeling
use no augmentation.

\paragraph{Loss functions.}
The occupancy threshold in \cref{eq:lrgb} is $\tau = 0.01$. The weight of the occupancy loss in
\cref{eq:objective} is $1$ for all variants except uncertainty weighting. The balanced occupancy loss
averages the squared error separately over the occupied ($\alpha > \tau$) and empty
($\alpha \leq \tau$) masked voxels and weights each average by $0.5$. Uncertainty
weighting~\citep{kendall2018multitask} learns one log-variance per loss. At the end of pretraining,
these are $-3.30$ for color and $-3.64$ for occupancy, which corresponds to a color weight of about
$0.7$ relative to the occupancy weight.

\paragraph{Shuffled target and zero input.}
For the shuffled occupancy target in \cref{tab:targets}, we use the structure-first schedule and permute the target uniformly at random over all $160^3$ voxels of the padded grid. A new permutation is drawn for each
scene at every iteration. This preserves the distribution of the opacity values and removes their
spatial structure. The color loss is computed on the voxels whose shuffled opacity is above $\tau$.
With zero input, all input channels are zero and we reconstruct opacity in
the masked patches, so the encoder receives only positional information.

\paragraph{Hardware and software.}
Unless marked with $\dagger$, encoders are pretrained on one node with eight NVIDIA H200 SXM GPUs
(141 GB each) and two scenes per GPU, i.e., a batch size of $16$. For the official settings in
\cref{tab:robust}, the batch size is $32$. Pretraining for 300 epochs takes about $11.6$ hours. The encoders
marked with $\dagger$ are pretrained separately on four A100 GPUs, on the same data and with the same
batch size of $16$. We finetune the final-epoch checkpoint on a single H200 GPU (on an A100 GPU for the
equal-weighting encoder marked with $\dagger$ in \cref{tab:budget}). At a given label fraction and for each additional subset in \cref{tab:subsets}, all models are finetuned on the same labeled
scenes. We use PyTorch 2.7.0 with CUDA 11.8.

\paragraph{Semantic voxel labeling.}
We transfer the ScanNet mesh annotations of the 20 benchmark classes to the voxels of the NeRF-RPN
ScanNet grids. We finetune the voxel-labeling network of NeRF-MAE, which consists of the
pretrained Swin encoder and a voxel decoder with skip connections, on the NeRF-RPN ScanNet split. We
select the checkpoint with the best validation mIoU and report test mIoU over the 20 classes, all of
which occur in the test scenes. With $10\%$ of the labels, there are six training scenes.

\section{Additional Results}
\label{app:results}

\paragraph{Number of runs.}
For each pretrained variant in \cref{tab:seeds}, we pretrain three encoders with different seeds. For equal weighting and our two
strategies, we finetune each encoder six times at every label fraction. For occupancy only, we do so with $25\%$ and $50\%$ of the labels, and there are $12$ finetuning
runs in total with $10\%$ and with $100\%$. For \cref{tab:ablation}, we also pretrain three encoders for each of the other constant weights and for the
step schedule, with $11$ to $15$ finetuning runs in total per variant and label fraction. For each remaining
pretrained variant in \cref{tab:ablation,tab:targets} and for the
pretrained models in \cref{tab:scannet}, we finetune one encoder three times. For the official settings in \cref{tab:robust}, we pretrain one encoder per variant with a learning rate of $10^{-4}$. With $3\times10^{-4}$, we pretrain three encoders each for equal weighting and the constant weight of $0.1$ and one for the schedule.
We finetune each of these encoders six times with $10\%$ and three times with $25\%$ and $100\%$ of the labels. On each additional
subset, we finetune each of the three encoders per strategy twice. \cref{tab:reliance} also contains variants that \cref{tab:seeds} does not report with $25\%$ and $50\%$ of the labels. For the step schedule,
we finetune three encoders ($9$ and $11$ runs in total). For the constant weights $0.05$, $0.25$, $0.384$ and $0.5$, we finetune two encoders twice each with $50\%$ of the labels. We compute differences before rounding.

\paragraph{Paired comparison.}
Since the encoders pretrained with equal weighting and with our two strategies are finetuned on the same labeled scenes with
the same seeds, we compare pairs of runs with the same pretraining and finetuning seed
(\cref{tab:paired}).
With our default settings, both of our strategies improve over equal weighting on the test split for all three pretraining seeds at every label fraction, by $0.017$ to $0.116$ AP@50. Of the two, the constant weight of $0.1$ is better
with $10\%$ of the labels, while with the other fractions, neither is consistently better.

\begin{table}[h]
\centering
\footnotesize
\setlength{\tabcolsep}{2.4pt}
\begin{tabular}{l cc cc cc}
\toprule
 & \multicolumn{2}{c}{$w{=}0.1$ vs.\ equal} & \multicolumn{2}{c}{Schedule vs.\ equal} & \multicolumn{2}{c}{$w{=}0.1$ vs.\ schedule} \\
\cmidrule(lr){2-3}\cmidrule(lr){4-5}\cmidrule(lr){6-7}
Labels & $\Delta$ per seed & \# & $\Delta$ per seed & \# & Mean $\Delta$ & \# \\
\midrule
10\%  & .078/.056/.052 & 18 & .063/.041/.017 & 16 & $+$.022 & 14 \\
25\%  & .042/.032/.116 & 17 & .032/.044/.037 & 14 & $+$.026 & 10 \\
50\%  & .020/.052/.049 & 15 & .062/.085/.046 & 17 & $-$.024 & 7 \\
100\% & .028/.068/.072 & 14 & .039/.099/.037 & 15 & $-$.002 & 10 \\
\bottomrule
\end{tabular}
\caption{\textbf{Paired differences in Front3D AP@50} on the test split between equal weighting, the constant weight of $0.1$ and the
structure-first schedule. $\Delta$ is the difference between the first and the second strategy in the column header, averaged for each
pretraining seed or over all runs. \# is the number of finetuning runs, out of $18$, in which the first strategy
performs better.}
\label{tab:paired}
\end{table}

\paragraph{Unused training scenes.}
\cref{tab:heldout} reports the differences in AP@50 on the unused training scenes with $95\%$ confidence intervals. Rooms of the same house are not independent, so
we resample houses. On average, our strategies outperform equal weighting at all three label fractions and in all other settings evaluated, except for the schedule with a learning rate of $3\times10^{-4}$ and $25\%$ of the labels. The confidence intervals include zero for both strategies with a learning rate of $3\times10^{-4}$ and for the constant weight of $0.1$ with $10^{-4}$ and $25\%$ of the labels. The other intervals exclude zero. Some of the unused scenes ($7$, $16$ and $20$ with $10\%$, $25\%$ and $50\%$ of the labels) are rooms of a house that also contains a labeled scene. Both strategies still improve over equal weighting by $0.040$ to $0.061$ without these scenes (default settings). Equal weighting with these settings and $10\%$ of the labels is on par with training from
scratch on the default subset, as on the test split, but better on the four additional subsets (by $0.040$ on average, not in the table). With the same seeds, the constant weight of $0.1$ improves over $w{=}0$ by $0.015$, $0.024$ and $0.022$ with $10\%$, $25\%$ and $50\%$ of the labels, but the intervals include zero (not in the table).

\begin{table}[h]
\centering
\footnotesize
\setlength{\tabcolsep}{2.8pt}
\begin{tabular}{l cc}
\toprule
 & Constant $w{=}0.1$ & Structure-first \\
\midrule
\multicolumn{3}{l}{\emph{compared with equal weighting}} \\
10\% labels & $+.057$\,{\scriptsize$[+.026,+.093]$} & $+.039$\,{\scriptsize$[+.013,+.063]$} \\
25\% labels & $+.059$\,{\scriptsize$[+.022,+.094]$} & $+.042$\,{\scriptsize$[+.013,+.070]$} \\
50\% labels & $+.036$\,{\scriptsize$[+.002,+.067]$} & $+.037$\,{\scriptsize$[+.011,+.061]$} \\
\midrule
\multicolumn{3}{l}{\emph{compared with equal weighting, other settings}} \\
10\%, 4 random subsets & $+.045$\,{\scriptsize$[+.029,+.062]$} & $+.037$\,{\scriptsize$[+.022,+.053]$} \\
10\%, LR $10^{-4}$ & $+.046$\,{\scriptsize$[+.020,+.076]$} & $+.044$\,{\scriptsize$[+.013,+.078]$} \\
10\%, LR $3\times10^{-4}$ & $+.023$\,{\scriptsize$[-.017,+.060]$} & $+.018$\,{\scriptsize$[-.011,+.046]$} \\
25\%, LR $10^{-4}$ & $+.012$\,{\scriptsize$[-.077,+.081]$} & $+.042$\,{\scriptsize$[+.016,+.067]$} \\
25\%, LR $3\times10^{-4}$ & $+.029$\,{\scriptsize$[-.025,+.069]$} & $-.025$\,{\scriptsize$[-.144,+.055]$} \\
10\%, 1200 epochs & -- & $+.078$\,{\scriptsize$[+.024,+.129]$} \\
\midrule
\multicolumn{3}{l}{\emph{compared with training from scratch}} \\
10\% labels & $+.055$\,{\scriptsize$[+.018,+.093]$} & $+.037$\,{\scriptsize$[+.002,+.072]$} \\
25\% labels & $+.064$\,{\scriptsize$[+.004,+.114]$} & $+.047$\,{\scriptsize$[+.001,+.090]$} \\
50\% labels & $+.088$\,{\scriptsize$[+.038,+.137]$} & $+.089$\,{\scriptsize$[+.041,+.140]$} \\
\bottomrule
\end{tabular}
\caption{\textbf{Differences in AP@50 on the unused training scenes} between our strategies and the model named in italics. In the second block, the setting of the row also applies to equal weighting
(\cref{tab:robust,tab:budget}; LR: official settings with this learning rate). Brackets denote $95\%$ bootstrap confidence intervals over houses (which can contain several scenes), pretraining seeds and finetuning seeds. In the rows with $1200$ epochs or an LR, we compare one encoder per variant with the same pretraining seed, so the intervals do not cover pretraining seeds. The exception is $w{=}0.1$ with LR $3\times10^{-4}$ (three encoders). --: not evaluated.}
\label{tab:heldout}
\end{table}

\paragraph{Gradients of the two losses.}
We compute the gradients of the color loss and of the occupancy loss with respect to the encoder on $12$ batches of $16$ pretraining scenes, for the initial weights and the checkpoints after $50, 100, \dots, 300$ epochs of all three pretraining seeds. For each checkpoint, we take the median over the batches of the ratio of the two gradient norms. We multiply the color gradient by its weight and report geometric means over seeds and epochs. With equal weighting, the ratio is $23$ at the initial weights,
$13$ after $50$ and $100$ epochs ($8$ to $26$ for single checkpoints) and $2.3$ after $250$ and $300$ epochs. With the constant weight of $0.1$, it is $1.1$ ($0.3$ to $4.2$) after $50$ and $100$ epochs and $0.3$ after $250$ and $300$ epochs.
With the structure-first schedule, it is $0.5$ after $50$ epochs, when the color weight is still low, and between $1.6$ and $3.6$ at the later checkpoints. The patch embedding accounts for most of both gradient norms. For the four stages of the encoder
alone, the ratio after $50$ and $100$ epochs is $5.3$ with equal weighting and $0.7$ with $w{=}0.1$.

\begin{table}[t]
\centering
\footnotesize
\setlength{\tabcolsep}{1.8pt}
\begin{tabular}{l cccc c}
\toprule
 & \multicolumn{4}{c}{10\% labels} & 25\% labels \\
\cmidrule(lr){2-5}\cmidrule(lr){6-6}
Pretraining & AP@50 & No color & Darker & Brighter & No color \\
\midrule
\multicolumn{6}{l}{\emph{default settings, LR $10^{-3}$}} \\
equal weighting & 0.112 & $-46$\,{\scriptsize$[-55,-36]$} & $-22$ & $-30$ & $-41$ \\
\constantrow
$w{=}0.1$ & 0.169 & $-10$\,{\scriptsize$[-17,-3]$} & $+2$ & $-5$ & $-12$ \\
\schedulerow
structure-first & 0.151 & $-29$\,{\scriptsize$[-40,-16]$} & $-15$ & $-16$ & $-24$ \\
\midrule
\multicolumn{6}{l}{\emph{official settings, LR $10^{-4}$}} \\
equal weighting & 0.138 & $-54$\,{\scriptsize$[-65,-40]$} & $-13$ & $-5$ & $-25$ \\
\constantrow
$w{=}0.1$ & 0.184 & $-17$\,{\scriptsize$[-26,-8]$} & $+1$ & $-8$ & $-9$ \\
\schedulerow
structure-first & 0.181 & $-42$\,{\scriptsize$[-50,-31]$} & $-5$ & $-5$ & $-17$ \\
\midrule
\multicolumn{6}{l}{\emph{official settings, LR $3\times10^{-4}$}} \\
equal weighting & 0.197 & $-57$\,{\scriptsize$[-65,-47]$} & $-15$ & $-18$ & $-30$ \\
\constantrow
$w{=}0.1$ & 0.221 & $-27$\,{\scriptsize$[-35,-20]$} & $-4$ & $-9$ & $-16$ \\
\schedulerow
structure-first & 0.203 & $-44$\,{\scriptsize$[-51,-36]$} & $-7$ & $-12$ & $-25$ \\
\bottomrule
\end{tabular}
\caption{\textbf{Reliance on color for each learning rate (LR).} AP@50 on the unused training scenes and its relative change (\%) for three inputs of \cref{tab:input}.
Brackets: $95\%$ confidence intervals (see \cref{tab:heldout}; number of encoders: \cref{tab:robust}).}
\label{tab:lr}
\end{table}

\paragraph{Learning rate of pretraining.}
With a learning rate of $3\times10^{-4}$, the AP@50 gain of $w{=}0.1$ over equal weighting differs between the three pretraining seeds. On the test split, it is $0.024$, $0.029$ and $-0.003$ with $10\%$ of the labels, $0.059$, $-0.079$ and $0.090$ with $25\%$, and $0.051$, $0.069$ and $0.022$ with $100\%$.
On the unused scenes, it is $0.027$, $0.054$ and $-0.011$ with $10\%$ and $0.053$, $-0.018$ and $0.050$ with $25\%$. On average, the gain with $10\%$ and $25\%$ is smaller than with our default settings, although the color weight has a similar or larger effect on pretraining. After $50$ and $100$ epochs, the ratio of the two gradient norms is
$10$ with equal weighting and $0.9$ with $w{=}0.1$ ($13$ and $1.1$ with our default settings). Compared with $w{=}0.1$, equal weighting increases the occupancy loss by $40\%$ in the first $30$ epochs and by $7\%$
in the last $30$ ($18\%$ and $5\%$ with our default settings). In \cref{tab:lr}, AP@50 decreases most for equal weighting except for brighter colors with a learning rate of $10^{-4}$, where the decrease is similar for all three models.

\paragraph{Detection with a changed input.}
For \cref{tab:input}, we change the input of the $69$ models of the five variants in the table, finetuned on the default $10\%$ subset. We compute the brightness of a voxel as $0.299R+0.587G+0.114B$. For \cref{tab:reliance}, we remove the color only at test time, for all constant weights and schedules that we pretrain for 300 epochs with the default settings and finetune with $10\%$ (default subset), $25\%$ or $50\%$ of the labels. For the five variants with a mean weight of $0.5$ and $10\%$ of the labels, the decrease is $29\%$ (structure-first) to $42\%$ (linear), with overlapping confidence intervals.
\cref{tab:inputsplits} reports three of the changes on the test and the validation split. Among the pretrained models, AP@50 decreases most for equal weighting on both splits and for all three changes, followed by the schedule and $w{=}0.1$. With $w{=}0$, it decreases least or increases. When we multiply all colors by $0.5$, the confidence interval of the difference between the decreases of the schedule and of equal weighting on the unused scenes includes zero.

For \cref{tab:ftflat}, we finetune $39$ models with $10\%$ of the labels on grids in which all voxels have the mean color, with the same seeds and labeled scenes as the models with color. Among the pretrained models,
the constant weights of $0$ and $0.1$ achieve the highest AP@50 in this setting, on the unused scenes and on the test split. On the unused scenes, they improve over equal weighting by $0.025$ and $0.026$ in AP@50 and by $0.027$ and $0.037$ in AP@25,
but the confidence intervals include zero. Training from scratch without color is on par with both of them in AP@50 and lower in AP@25 ($0.522$ vs.\ $0.548$ and $0.558$).

On ScanNet, we remove the color only at test time, for the detectors in \cref{tab:scannet} finetuned with $25\%$, $50\%$ or $100\%$ of the labels. The decrease with $100\%$ of the labels is largest for equal weighting on both splits and at both IoU thresholds (\cref{tab:scannetcolor}). With fewer labels, the difference between equal weighting and the schedule is not consistent. AP@25 with $50\%$ of the labels decreases by $17\%$ for equal weighting and $21\%$ for the schedule (test) and by $24\%$ and $16\%$ (validation). With $25\%$, the decreases are $32\%$ and $11\%$ (test) and $23\%$ and $22\%$ (validation).

\begin{table*}[t]
\centering
\footnotesize
\setlength{\tabcolsep}{2.6pt}
\begin{tabular}{l cccccccc}
\toprule
Pretraining & No color & Half contrast & Inverted & Gray & Darker & Brighter & Warmer & Half opacity \\
\midrule
from scratch & $-3$\,{\scriptsize$[-21,19]$} & $+7$\,{\scriptsize$[-8,25]$} & $-43$\,{\scriptsize$[-57,-27]$} & $-4$\,{\scriptsize$[-18,11]$} & $+13$\,{\scriptsize$[0,28]$} & $-7$\,{\scriptsize$[-17,4]$} & $-5$\,{\scriptsize$[-15,5]$} & $-32$\,{\scriptsize$[-43,-18]$} \\
$w{=}0$ & $-2$\,{\scriptsize$[-9,5]$} & $+2$\,{\scriptsize$[-4,8]$} & $-6$\,{\scriptsize$[-15,3]$} & $-1$\,{\scriptsize$[-5,1]$} & $0$\,{\scriptsize$[-6,5]$} & $-3$\,{\scriptsize$[-7,1]$} & $0$\,{\scriptsize$[-3,4]$} & $-47$\,{\scriptsize$[-55,-37]$} \\
$w{=}0.1$ & $-10$\,{\scriptsize$[-17,-3]$} & $-2$\,{\scriptsize$[-7,3]$} & $-22$\,{\scriptsize$[-31,-13]$} & $-1$\,{\scriptsize$[-4,1]$} & $+2$\,{\scriptsize$[-3,7]$} & $-5$\,{\scriptsize$[-10,0]$} & $-1$\,{\scriptsize$[-5,3]$} & $-42$\,{\scriptsize$[-49,-33]$} \\
structure-first & $-29$\,{\scriptsize$[-40,-16]$} & $-10$\,{\scriptsize$[-17,-2]$} & $-53$\,{\scriptsize$[-66,-40]$} & $-3$\,{\scriptsize$[-6,1]$} & $-15$\,{\scriptsize$[-23,-6]$} & $-16$\,{\scriptsize$[-23,-9]$} & $-4$\,{\scriptsize$[-10,2]$} & $-43$\,{\scriptsize$[-50,-34]$} \\
equal weighting & $-46$\,{\scriptsize$[-55,-36]$} & $-16$\,{\scriptsize$[-24,-6]$} & $-82$\,{\scriptsize$[-86,-74]$} & $-4$\,{\scriptsize$[-9,1]$} & $-22$\,{\scriptsize$[-35,-6]$} & $-30$\,{\scriptsize$[-39,-20]$} & $-3$\,{\scriptsize$[-9,4]$} & $-42$\,{\scriptsize$[-52,-31]$} \\
\bottomrule
\end{tabular}
\caption{\textbf{Test with a changed input.} Relative change of AP@50 (\%) on the unused training scenes with $10\%$ of the labels. No color: all voxels have the mean color of the
occupied voxels. Half contrast: the distance of each color to this mean is halved. Inverted: the brightness of each voxel is mirrored at the mean brightness of the occupied voxels by adding the same value to its three channels, without clipping. Gray: only the brightness is kept.
Darker and brighter: all colors are multiplied by $0.5$ and $1.5$. Warmer: red is multiplied by $1.2$ and blue by $0.7$. For these three, values above $1$ are set to $1$. Half opacity: all opacities are halved. Brackets: $95\%$ confidence intervals (see \cref{tab:heldout}).}
\label{tab:input}
\end{table*}

\begin{table}[t]
\centering
\footnotesize
\setlength{\tabcolsep}{3pt}
\begin{tabular}{l ccc}
\toprule
Pretraining & 10\% labels & 25\% labels & 50\% labels \\
\midrule
from scratch & $-3$\,{\scriptsize$[-21,19]$} & $-1$\,{\scriptsize$[-11,11]$} & $-5$\,{\scriptsize$[-17,8]$} \\
\midrule
\multicolumn{4}{l}{\emph{constant weights}} \\
$w{=}0$ & $-2$\,{\scriptsize$[-9,5]$} & $0$\,{\scriptsize$[-4,4]$} & $-3$\,{\scriptsize$[-8,3]$} \\
$w{=}0.05$ & $-6$\,{\scriptsize$[-14,2]$} & -- & $-12$\,{\scriptsize$[-21,-4]$} \\
\constantrow
$w{=}0.1$ & $-10$\,{\scriptsize$[-17,-3]$} & $-12$\,{\scriptsize$[-18,-7]$} & $-15$\,{\scriptsize$[-22,-8]$} \\
$w{=}0.25$ & $-35$\,{\scriptsize$[-43,-25]$} & -- & $-22$\,{\scriptsize$[-31,-12]$} \\
$w{=}0.384$ & $-40$\,{\scriptsize$[-50,-30]$} & -- & $-21$\,{\scriptsize$[-31,-10]$} \\
$w{=}0.5$ & $-41$\,{\scriptsize$[-51,-31]$} & -- & $-24$\,{\scriptsize$[-34,-13]$} \\
$w{=}1$ (equal) & $-46$\,{\scriptsize$[-55,-36]$} & $-41$\,{\scriptsize$[-49,-32]$} & $-28$\,{\scriptsize$[-37,-18]$} \\
\midrule
\multicolumn{4}{l}{\emph{schedules}} \\
\schedulerow
structure-first & $-29$\,{\scriptsize$[-40,-16]$} & $-24$\,{\scriptsize$[-34,-15]$} & $-21$\,{\scriptsize$[-29,-12]$} \\
step & $-40$\,{\scriptsize$[-55,-26]$} & $-32$\,{\scriptsize$[-41,-22]$} & $-22$\,{\scriptsize$[-31,-11]$} \\
linear & $-42$\,{\scriptsize$[-51,-30]$} & -- & -- \\
reverse & $-40$\,{\scriptsize$[-51,-26]$} & -- & -- \\
\bottomrule
\end{tabular}
\caption{\textbf{Test without color for all color weights.} Relative change of AP@50 (\%) on the unused training scenes of each label fraction when all voxels have the mean color of the occupied voxels.
Brackets denote $95\%$ confidence intervals (see \cref{tab:heldout}). For the linear and the reverse schedule (one encoder each), the intervals do not cover pretraining seeds. --: not evaluated.}
\label{tab:reliance}
\end{table}

\begin{table}[t]
\centering
\footnotesize
\setlength{\tabcolsep}{4pt}
\begin{tabular}{l cc cc}
\toprule
 & \multicolumn{2}{c}{Unused (110 scenes)} & \multicolumn{2}{c}{Test (17 scenes)} \\
\cmidrule(lr){2-3}\cmidrule(lr){4-5}
Pretraining & Color & No color & Color & No color \\
\midrule
from scratch & 0.114 & 0.152 & 0.105 & 0.145 \\
$w{=}0$ & 0.153 & 0.150 & 0.145 & 0.138 \\
\constantrow
$w{=}0.1$ & 0.163 & 0.152 & 0.160 & 0.157 \\
\schedulerow
structure-first & 0.136 & 0.141 & 0.139 & 0.133 \\
equal weighting & 0.111 & 0.126 & 0.121 & 0.133 \\
\bottomrule
\end{tabular}
\caption{\textbf{Finetuning without color.} AP@50 with $10\%$ of the labels. No color: all voxels have the mean color of the occupied voxels in finetuning, checkpoint selection and testing. We finetune three encoders per pretrained variant, with three seeds each (from scratch: three runs). For both columns of a split, we use the same encoders and seeds (pretrained: a subset of those in \cref{tab:seeds}).}
\label{tab:ftflat}
\end{table}

\begin{table}[t]
\centering
\footnotesize
\setlength{\tabcolsep}{2.2pt}
\begin{tabular}{l ccc ccc}
\toprule
 & \multicolumn{3}{c}{Test (17 scenes)} & \multicolumn{3}{c}{Validation (20 scenes)} \\
\cmidrule(lr){2-4}\cmidrule(lr){5-7}
Pretraining & No color & Darker & Brighter & No color & Darker & Brighter \\
\midrule
from scratch & $+16$ & $-7$ & $-4$ & $-18$ & $-1$ & $-6$ \\
$w{=}0$ & $-14$ & $+3$ & $-2$ & $-15$ & $-8$ & $-10$ \\
$w{=}0.1$ & $-15$ & $-10$ & $-6$ & $-20$ & $-16$ & $-14$ \\
structure-first & $-41$ & $-19$ & $-8$ & $-23$ & $-30$ & $-25$ \\
equal weighting & $-57$ & $-26$ & $-31$ & $-52$ & $-37$ & $-39$ \\
\bottomrule
\end{tabular}
\caption{\textbf{Changed colors on the test and validation splits.} Relative change of AP@50 (\%) with $10\%$ of the labels (see \cref{tab:input}).}
\label{tab:inputsplits}
\end{table}

\begin{table}[t]
\centering
\footnotesize
\setlength{\tabcolsep}{4pt}
\begin{tabular}{l cc cc}
\toprule
 & \multicolumn{2}{c}{Test (15 scenes)} & \multicolumn{2}{c}{Validation (15 scenes)} \\
\cmidrule(lr){2-3}\cmidrule(lr){4-5}
Pretraining & AP@25 & AP@50 & AP@25 & AP@50 \\
\midrule
from scratch & $-5$ & $+5$ & $-1$ & $-26$ \\
$w{=}0.1$ & $-14$ & $-32$ & $-13$ & $-27$ \\
structure-first & $-18$ & $-42$ & $-6$ & $-33$ \\
equal weighting & $-20$ & $-59$ & $-20$ & $-45$ \\
\bottomrule
\end{tabular}
\caption{\textbf{ScanNet detectors without color.} Relative change of AP (\%) with $100\%$ of the labels when all voxels have the mean color of the occupied voxels. We pretrain one encoder per variant and average over three finetuning runs (for training from scratch, three of the six runs in \cref{tab:scannet}).}
\label{tab:scannetcolor}
\end{table}

\paragraph{Gain by object.}
For \cref{fig:lowweight}(c), we use the models finetuned with $10\%$ of the labels, on the default and the four additional subsets, and evaluate each object
in the subsets in which its scene is unused. We compare the mean brightness of the occupied voxels inside the
ground-truth box with that of the occupied voxels between this box and the box obtained by moving each face outward by six voxels. We omit objects without occupied voxels, which leaves $896$ objects. We keep
as many top-scoring proposals as there are ground-truth objects in the unused scenes and assign each to the object with the highest IoU. We count an object as detected if one of its proposals has an IoU above $0.25$. With a
threshold of $0.5$, the gain of our two strategies over equal weighting is similar in all five groups ($4$ to $6$ and $3$ to $5$ points).
For the test without color, we use only the default subset, i.e., $801$ of these objects, with the same group boundaries. We compute the mean IoU over $42$ pairs of runs per strategy with the same seeds and labeled scenes.

\begin{table}[h]
\centering
\footnotesize
\setlength{\tabcolsep}{4.5pt}
\begin{tabular}{l cc cc}
\toprule
 & \multicolumn{2}{c}{10\% labels} & \multicolumn{2}{c}{100\% labels} \\
\cmidrule(lr){2-3}\cmidrule(lr){4-5}
Pretraining & AP@25 & R@50 & AP@25 & R@50 \\
\midrule
from scratch            & 0.423 & 0.257 & 0.788 & 0.620 \\
equal weighting         & 0.485 & 0.310 & 0.791 & 0.680 \\
$w{=}0.5$               & 0.519 & 0.337 & 0.817 & 0.690 \\
$w{=}0.384$             & 0.531 & 0.362 & 0.809 & 0.675 \\
$w{=}0.25$              & 0.536 & 0.360 & 0.814 & 0.672 \\
$w{=}0.1$               & \textbf{0.558} & \textbf{0.375} & 0.824 & \textbf{0.710} \\
$w{=}0.05$              & 0.507 & 0.350 & 0.805 & 0.663 \\
$w{=}0$                 & 0.515 & 0.344 & 0.815 & 0.696 \\
step                    & 0.529 & 0.348 & 0.805 & 0.698 \\
structure-first         & 0.535 & 0.343 & \textbf{0.826} & 0.706 \\
\bottomrule
\end{tabular}
\caption{\textbf{AP@25 and recall on the Front3D test split} for training from scratch, the constant weights, the step schedule and
the structure-first schedule in \cref{tab:ablation}. R@50 is the fraction of ground-truth boxes matched by
one of the top 300 proposals at IoU $0.5$. All constant weights below $1$ and the two
schedules outperform equal weighting in AP@25 and R@50 with $10\%$ of the labels.}
\label{tab:recall}
\end{table}

\begin{figure*}[t]
  \centering
  \includegraphics[width=\textwidth]{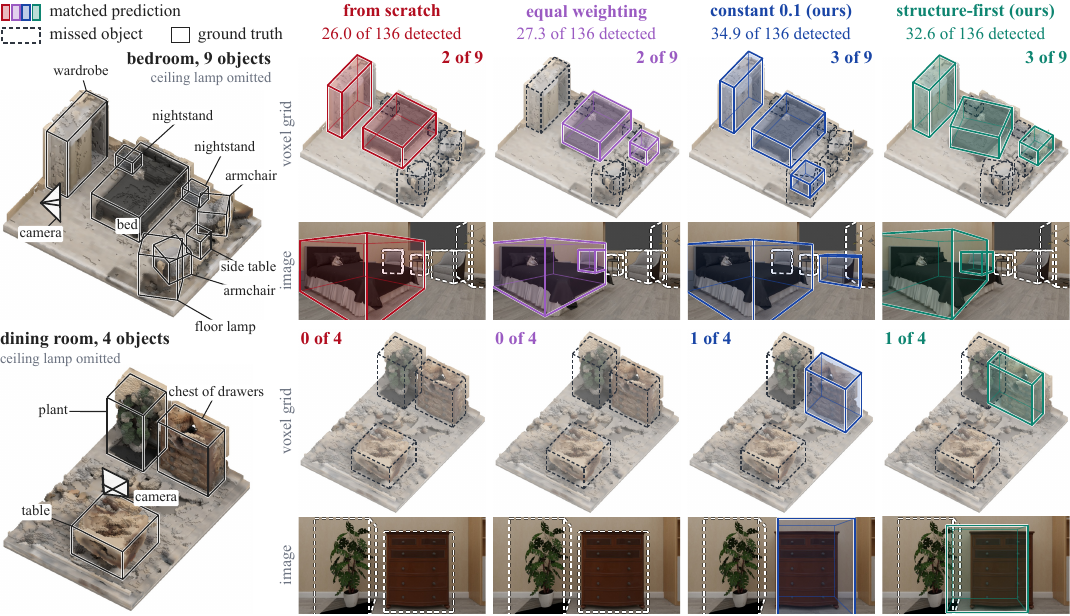}
  \caption{\textbf{Additional qualitative results on Front3D with $10\%$ of the labels.} Two more test scenes,
  shown as in \cref{fig:qualitative}. The number of objects detected in the 17 test scenes, averaged over the runs
  in \cref{tab:seeds}, is given below the name of each method.}
  \label{fig:qualsuppfront}
\end{figure*}

\paragraph{Results on the validation split.}
\cref{tab:val} reports AP@50 on the 20 validation scenes, on which we also select the checkpoints, for the runs in
\cref{tab:seeds,tab:ablation,tab:targets}. As on the test split, our two strategies outperform equal
weighting on average at every label fraction and on each of the four additional $10\%$ subsets. For individual
pretraining seeds, they do so in $20$ of the $24$ combinations of strategy, label fraction and seed, compared with all $24$ on the test split. With $10\%$ of the labels, $0.1$ is again the
best constant weight. With $100\%$, the structure-first schedule again outperforms the constant weight
of $0.5$, and pretraining with the shuffled target is again worse than training from scratch. With $25\%$ of the labels and a learning rate of $3\times10^{-4}$, the schedule is again worse than equal weighting (same seed, $0.312$ vs.\ $0.349$).

The following results differ between the splits. On the validation split, the constant weight of $0.1$ outperforms
the structure-first schedule with $50\%$ ($0.439$ vs.\ $0.402$) and $100\%$ of the labels ($0.570$ vs.\ $0.550$). With $100\%$, $w{=}0$ outperforms $w{=}0.1$
($0.587$ vs.\ $0.570$), and zero input without the balanced loss outperforms training from scratch ($0.501$ vs.\ $0.450$). For the official settings, $w{=}0.1$ is on par with equal weighting at a learning rate of $10^{-4}$ with $25\%$ of the labels ($0.273$ vs.\ $0.277$), and so is the schedule at $3\times10^{-4}$ with $10\%$ (same seed, $0.236$ vs.\ $0.234$).

On the ScanNet validation split, pretraining improves the mIoU of semantic voxel labeling, from $0.122$ to
$0.169$--$0.178$ with $100\%$ of the labels and from $0.083$ to $0.099$--$0.108$ with $10\%$. For detection with $100\%$ of the
labels, equal weighting and $w{=}0.1$ improve AP@25 ($0.520$ and $0.522$ vs.\ $0.491$), but the schedule does not ($0.490$). None of the three improves AP@50 ($0.132$--$0.157$ vs.\ $0.167$). With $25\%$ and $50\%$, equal weighting and the schedule improve both metrics, but with $50\%$, AP@25 is higher for equal weighting ($0.476$ vs.\ $0.464$).

\begin{table}[h]
\centering
\footnotesize
\setlength{\tabcolsep}{1.6pt}
\begin{tabular}{l cccc}
\toprule
Pretraining & 10\% & 25\% & 50\% & 100\% \\
\midrule
from scratch & 0.116\,\scriptsize$\pm$.013 & 0.261\,\scriptsize$\pm$.010 & 0.349\,\scriptsize$\pm$.027 & 0.450\,\scriptsize$\pm$.006 \\
\midrule
equal weighting & 0.111\,\scriptsize$\pm$.019 & 0.248\,\scriptsize$\pm$.008 & 0.393\,\scriptsize$\pm$.019 & 0.516\,\scriptsize$\pm$.005 \\
$w{=}0.5$ & 0.117\,\scriptsize$\pm$.025 & -- & -- & 0.529\,\scriptsize$\pm$.009 \\
$w{=}0.384$ & 0.122\,\scriptsize$\pm$.012 & -- & -- & 0.532\,\scriptsize$\pm$.051 \\
$w{=}0.25$ & 0.133\,\scriptsize$\pm$.016 & -- & -- & 0.528\,\scriptsize$\pm$.022 \\
\constantrow
$w{=}0.1$ & 0.145\,\scriptsize$\pm$.037 & 0.301\,\scriptsize$\pm$.037 & 0.439\,\scriptsize$\pm$.007 & 0.570\,\scriptsize$\pm$.022 \\
$w{=}0.05$ & 0.125\,\scriptsize$\pm$.011 & -- & -- & 0.526\,\scriptsize$\pm$.038 \\
$w{=}0$ & 0.135\,\scriptsize$\pm$.012 & 0.278\,\scriptsize$\pm$.012 & 0.416\,\scriptsize$\pm$.029 & 0.587\,\scriptsize$\pm$.017 \\
\midrule
\schedulerow
structure-first & 0.123\,\scriptsize$\pm$.011 & 0.272\,\scriptsize$\pm$.016 & 0.402\,\scriptsize$\pm$.014 & 0.550\,\scriptsize$\pm$.003 \\
step & 0.121\,\scriptsize$\pm$.031 & -- & -- & 0.562\,\scriptsize$\pm$.016 \\
linear & 0.096\,\scriptsize$\pm$.017 & -- & -- & 0.511\,\scriptsize$\pm$.021 \\
reverse & 0.098\,\scriptsize$\pm$.053 & -- & -- & 0.506\,\scriptsize$\pm$.025 \\
\midrule
uncertainty & 0.113\,\scriptsize$\pm$.047 & -- & -- & 0.482\,\scriptsize$\pm$.034 \\
balanced loss & 0.103\,\scriptsize$\pm$.047 & -- & -- & 0.569\,\scriptsize$\pm$.027 \\
shuffled target & 0.063\,\scriptsize$\pm$.028 & -- & -- & 0.410\,\scriptsize$\pm$.013 \\
zero input & 0.010\,\scriptsize$\pm$.007 & -- & -- & 0.501\,\scriptsize$\pm$.019 \\
zero input, balanced & 0.044\,\scriptsize$\pm$.040 & -- & -- & 0.399\,\scriptsize$\pm$.026 \\
\bottomrule
\end{tabular}
\caption{\textbf{Results on the validation split.} Validation AP@50 on Front3D (20 scenes) for the runs in \cref{tab:seeds,tab:ablation,tab:targets},
which report test AP@50 (--: not reported in these tables). Standard deviations are computed as in these tables.}
\label{tab:val}
\end{table}

\paragraph{Other metrics.}
Both of our strategies also outperform equal weighting in AP@25 and recall with $10\%$ and $100\%$ of the
labels (\cref{tab:recall}). AP@75 with $100\%$ of the labels is $0.088$ for $w{=}0.1$ and $0.084$ for the schedule, compared with $0.077$ for training from scratch and for equal
weighting. It is below $0.005$ for all four with $10\%$ of the labels.

\paragraph{Additional subsets of labeled scenes.}
\cref{tab:subsets} reports AP@50 for each of the four additional $10\%$ subsets in \cref{tab:robust}. The constant weight of $0.1$ and the schedule outperform equal weighting
in $23$ and $19$ of the $24$ paired runs.

\begin{table}[h]
\centering
\footnotesize
\setlength{\tabcolsep}{3.4pt}
\begin{tabular}{l cccc c}
\toprule
Pretraining & Subset 1 & Subset 2 & Subset 3 & Subset 4 & Mean \\
\midrule
from scratch          & 0.112 & 0.080 & 0.068 & 0.076 & 0.084 \\
equal weighting       & 0.161 & 0.106 & 0.086 & 0.104 & 0.114 \\
constant $w{=}0.1$    & \textbf{0.210} & 0.130 & \textbf{0.144} & \textbf{0.166} & \textbf{0.162} \\
structure-first       & 0.199 & \textbf{0.140} & 0.113 & 0.124 & 0.144 \\
\bottomrule
\end{tabular}
\caption{\textbf{Additional subsets of labeled scenes.} Front3D test AP@50 after finetuning on four additional random
subsets with $10\%$ of the labeled training scenes. Results are averaged over six finetuning runs (two for training
from scratch).}
\label{tab:subsets}
\end{table}

\begin{table}[h]
\centering
\footnotesize
\setlength{\tabcolsep}{3.4pt}
\begin{tabular}{l c cccc}
\toprule
Pretraining & Epochs & 10\% & 25\% & 50\% & 100\% \\
\midrule
equal weighting        & 100  & -- & -- & -- & 0.542$^\ast$ \\
structure-first        & 100  & -- & -- & -- & 0.571$^\ast$ \\
\midrule
equal weighting        & 300  & 0.109 & 0.255 & 0.421 & 0.522 \\
structure-first        & 300  & 0.149 & 0.293 & 0.485 & 0.580 \\
\midrule
equal weighting        & 600  & -- & -- & -- & 0.498 \\
structure-first$^\dagger$ & 600  & 0.166 & 0.338 & 0.460 & 0.541 \\
equal weighting        & 1200 & 0.209 & 0.247 & 0.427 & 0.518 \\
equal weighting$^\dagger$ & 1200 & -- & -- & -- & 0.589$^\ast$ \\
structure-first        & 1200 & 0.241 & 0.306 & 0.483 & 0.549$^\ast$ \\
\midrule
NeRF-MAE (official)     & 1200 & 0.296 & 0.347 & 0.563 & 0.615 \\
\bottomrule
\end{tabular}
\caption{\textbf{Number of pretraining epochs.} Front3D test AP@50. The results for 300 epochs are taken from
\cref{tab:seeds}, and all others are averaged over three finetuning runs of one encoder ($^\ast$: one run, --: not
evaluated). $\dagger$ denotes encoders
pretrained separately on four A100 GPUs. For the last row, we finetune the official NeRF-MAE
checkpoint~\citep{irshad2024nerfmae} with our protocol. It was pretrained with a batch size of $32$, a learning rate of
$3\times10^{-4}$ and a weight decay of $10^{-3}$.}
\label{tab:budget}
\end{table}

\paragraph{Number of pretraining epochs.}
\cref{tab:budget} reports results for $100$ to $1200$ epochs of pretraining. After 1200 epochs, the
structure-first schedule outperforms equal weighting with $10\%$, $25\%$ and $50\%$ of the labels for each of
the three finetuning seeds. With $100\%$ of the labels, individual runs vary considerably, and there
is no clear difference between the two beyond 300 epochs. After 600 epochs, the schedule is better on
average ($0.541$ vs.\ $0.498$), but its three runs ($\dagger$) range from $0.497$ to $0.620$, and one of
them accounts for most of this gain. After 1200 epochs, the only run of the schedule ($0.549$) is worse than equal
weighting with the same finetuning seed ($0.565$) and a second equal-weighting encoder ($0.589$). With $100\%$, the averages over three
runs are lower after 600 and 1200 epochs than after 300.

The official NeRF-MAE checkpoint is also pretrained with equal weighting and is taken after 1200 epochs of a
2000-epoch schedule. Its pretraining differs from ours in batch size, learning rate, weight decay and the
split of the pretraining scenes. Our equal-weighting encoders perform
worse than this checkpoint after 1200 epochs, so the number of epochs alone does not explain its higher
AP@50.

\begin{figure*}[t]
  \centering
  \includegraphics[width=\textwidth]{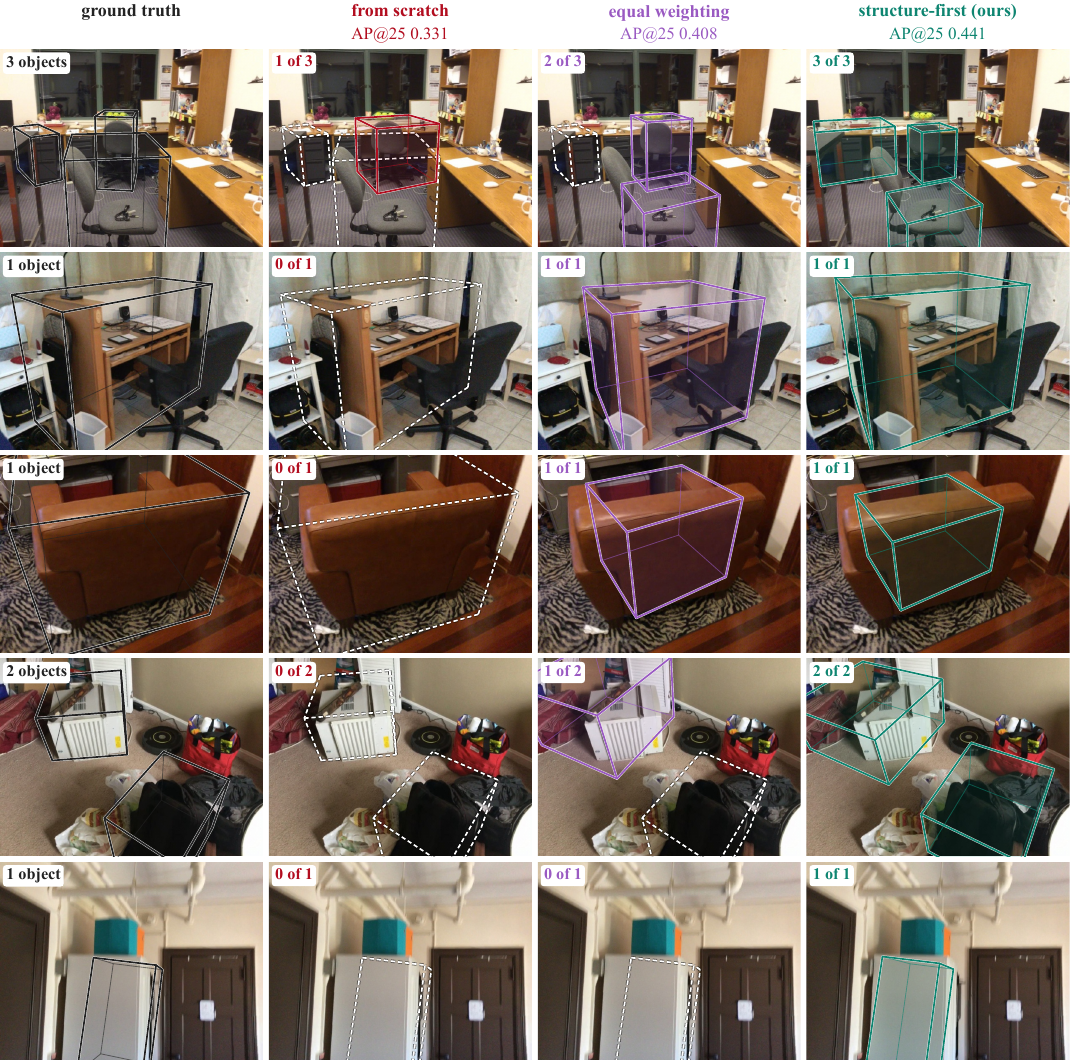}
  \caption{\textbf{Qualitative results on ScanNet with $50\%$ of the labels.} Examples from five test scenes. The
  AP@25 from \cref{tab:scannet} is given below the name of each method. Runs and boxes are selected as described in
  Appendix~\ref{app:results}, with matches at IoU $0.25$ (dashed: missed objects). In the first, fourth and fifth examples, the model
  pretrained with the structure-first schedule detects an object that the other two models miss. The ground-truth boxes and the object counts include only objects with at least $70\%$ of their box inside
  the image.}
  \label{fig:qualsuppscannet}
\end{figure*}

\paragraph{Qualitative examples.}
For each method and scene in \cref{fig:qualitative,fig:qualsuppfront,fig:qualsuppscannet}, we show a run whose number of
detected objects is closest to the mean over all runs. We keep as many top-scoring proposals as there are
ground-truth objects and draw only those that match a ground-truth object. In the Front3D scenes
(\cref{fig:qualitative,fig:qualsuppfront}), the ceiling lamps, which none of the runs shown detects, are included in the
object counts but not drawn. In the Front3D images, we only draw boxes of visible objects with at least a third
of the box in view, which excludes the bed and coffee table in \cref{fig:qualitative}.

\paragraph{Finetuning convergence.}
Finetuning converges within $1000$ epochs. We examine $82$ finetuning runs on Front3D and ScanNet with the
configuration in \cref{tab:hparams}. They start from random initialization or from encoders other than those
in \cref{tab:seeds,tab:ablation,tab:targets}, including those marked with $\dagger$. The median epoch of the best validation AP@50 is $680$, and
only two runs reach their best AP@50 in the last $100$ epochs.
From epoch $900$ to $1000$, the mean validation AP@50 changes by $0.001$.

\begin{table}[!htbp]
\centering
\footnotesize
\setlength{\tabcolsep}{5pt}
\begin{tabular}{l ccc}
\toprule
Pretraining & Stage 0 & Stage 1 & Stage 2 \\
\midrule
coordinates only         & 0.568 & 0.267 & 0.168 \\
\midrule
random initialization    & 0.781 & 0.585 & 0.568 \\
equal weighting$^\dagger$ & 0.802 & 0.589 & 0.493 \\
constant $w{=}0.5$       & 0.808 & 0.578 & 0.498 \\
zero input ($w{=}0$)     & 0.677 & 0.299 & 0.118 \\
shuffled target$^\dagger$ & 0.755 & 0.517 & 0.346 \\
linear schedule          & 0.807 & 0.582 & 0.520 \\
structure-first$^\dagger$ & 0.803 & 0.610 & 0.525 \\
\bottomrule
\end{tabular}
\caption{\textbf{Linear probing of objectness on frozen encoders.} AP over the sampled cells of the Front3D validation scenes for Swin stages $0$ to $2$. The probe is trained with $10\%$ of the labels. Positive cells are rarer at deeper stages, so values should only be compared within a stage. $\dagger$ denotes encoders
pretrained separately on four A100 GPUs. The other pretrained encoders use the configurations in \cref{tab:ablation,tab:targets} but come from
separate pretraining runs.}
\label{tab:readout}
\end{table}

\paragraph{Linear probing.}
To test whether the pretrained representations already differ before finetuning, we freeze each encoder and
train a linear probe on its multi-scale Swin features, without the detection head and its feature pyramid. The
probe predicts objectness, i.e., whether a cell of the feature grid lies inside a ground-truth box. Since
features can encode absolute position, as shown for convolutional networks~\citep{islam2020position}, we also
train a probe on only the normalized cell coordinates $x,y,z$. The encoders pretrained with equal
weighting, the constant weight of $0.5$ and the linear and structure-first schedules outperform this
coordinate baseline at stages $0$ to $2$, by up to $0.36$ AP (\cref{tab:readout}). The encoders
pretrained with zero input and with the shuffled target are worse than these four at all three stages, and the one
pretrained with zero input is also worse than the baseline at stage $2$. Among the remaining encoders,
the ranking under linear probing differs from that in detection. For example, a randomly initialized
encoder, which corresponds to training from scratch, achieves the highest AP at stage $2$.

\paragraph{Probe configuration.}
The probe is a single linear layer on the features of Swin stage $0$, $1$ or $2$. We train it with AdamW
for $40$ epochs with a batch size of $8192$, a learning rate of $10^{-2}$, no weight decay and no
augmentation. Per scene, we sample up to $512$ positive and $512$ negative
cells inside the scene volume for training and up to $2048$ of each for evaluation. Cells inside a ground-truth box of
any class are positive. We only use scenes with both positive and negative cells.
The coordinate baseline uses the same grid resolution, number of cells and linear probe.

\paragraph{Anchor-based head with fewer labels.}
We finetune the anchor-based detector in \cref{tab:heads} for $1000$ epochs with a batch size of $8$. With
$25\%$ of the labels, AP@50 is \mbox{$0.075 \pm 0.015$} for training from scratch, \mbox{$0.067 \pm 0.003$} for equal
weighting and \mbox{$0.060 \pm 0.031$} for the structure-first schedule, the reverse of the ranking with $50\%$ of the
labels. The standard deviation for the schedule is larger than
these differences. Finetuning with $10\%$ of the labels, for which we use $200$ epochs, does not yield a
usable detector.

\end{document}